\pdfoutput=1
\documentclass[11pt]{article}

\usepackage[preprint]{acl}
\hypersetup{
  pdfauthor={Jiaxin Bai, Jiaxuan Xiong, Weizhi Fei, Hao Shi, Hongjun Xu, Yufei Li, Yisen Gao, Haoyu Huang, Zhongwei Xie, Hong Ting Tsang, Boyi Zhang, Qiao Xiao, Yue Guo, Zixuan Yuan, Yangqiu Song},
  pdftitle={CodeWM-RL: Training a Small Language Model to Write Executable World Models from Verifier Feedback}
}
\usepackage{times}
\usepackage{latexsym}
\usepackage[T1]{fontenc}
\usepackage[utf8]{inputenc}
\usepackage{microtype}

\usepackage{graphicx}
\usepackage{amsmath,amssymb}
\usepackage{booktabs}
\usepackage{tabularx}
\usepackage{colortbl}
\usepackage{enumitem}
\usepackage{stfloats}
\usepackage{placeins}

\definecolor{oursbg}{RGB}{236,243,252}
\definecolor{groupbg}{RGB}{244,245,247}

\newcommand{\method}{CodeWM-RL}
\newcommand{\code}[1]{\texttt{#1}}
\newcommand{\Tfit}{\mathcal{T}_{\text{fit}}}
\newcommand{\pmsd}[2]{#1\,$\pm$\,\makebox[1.8em][r]{#2}}

\title{\method{}: Training a Small Language Model to Write\\Executable World Models from Verifier Feedback}
\author{
  Jiaxin Bai$^{1}$,
  Jiaxuan Xiong$^{1}$,
  Weizhi Fei$^{2}$,
  Hao Shi$^{2}$,
  Hongjun Xu$^{1}$, \\
  \bfseries Yufei Li$^{3}$,
  Yisen Gao$^{3}$,
  Haoyu Huang$^{3}$,
  Zhongwei Xie$^{3}$, \\
  \bfseries Hong Ting Tsang$^{3}$,
  Boyi Zhang$^{3}$,
  Qiao Xiao$^{3}$,
  Yue Guo$^{5}$, \\
  \bfseries Zixuan Yuan$^{4}$,
  Yangqiu Song$^{3}$ \\[4pt]
  \normalfont\normalsize $^{1}$Hong Kong Baptist University \quad $^{3}$The Hong Kong University of Science and Technology \\
  \normalfont\normalsize $^{2}$Tsinghua University \quad $^{4}$The Hong Kong University of Science and Technology (Guangzhou) \\
  \normalfont\normalsize $^{5}$Independent Researcher \\[2pt]
  \normalfont\normalsize \texttt{baijiaxin@hkbu.edu.hk} \\[3pt]
  \normalfont\normalsize \textbf{Code:} \href{https://github.com/HKBU-KnowComp/CodeWM-RL}{\texttt{github.com/HKBU-KnowComp/CodeWM-RL}} \;\textbar\; \textbf{Data:} \href{https://huggingface.co/datasets/HKBU-KnowComp/CodeWM-RL}{\texttt{HF Datasets}} \;\textbar\; \textbf{Models:} \href{https://huggingface.co/HKBU-KnowComp/CodeWM-RL}{\texttt{HF Hub}}
}

\begin{document}
\maketitle

\begin{abstract}
An executable world model is a program that simulates how an environment responds to actions,
so that a planner can use it to act. We train small open models to write such programs
from a short log of random play, but standard fine-tuning and reinforcement learning fall short for
three reasons. First, exact replay of the log favors shortcut programs that ignore rare
interactions such as picking up a key. Second, reinforcement learning improves the prediction of
state changes but harms the prediction of rewards, which random play rarely reveals. Third, more
accurate transition prediction does not mean better planning. We propose \method{}, which trains
each part of the program with the signal that can teach it: a replay reward that weighs rare
interactions equally, the fine-tuned model without RL for rewards, and selection by usefulness to
the planner. With Qwen3.5-4B, \method{} raises held-out test success over fine-tuning from 36.3\% to
44.2\% and success across all 33 environments from 31.8\% to 47.7\%, more than doubling test-time
search at equal budget. The gains carry over to Llama-3.1-8B and compound with reasoning on
Qwen3.5-9B, which reaches 64.0\% on the test set, matching or exceeding zero-shot DeepSeek-V3 671B,
and 88.5\% on nine unseen tasks.
\end{abstract}

\section{Introduction}
\label{sec:intro}

Planning agents need to know how their environment responds to actions. An executable world model
provides this as a program that predicts the next state, reward, and termination after an action.
Compared to neural world models \citep{planet,dreamerv3,tdmpc2}, programs can be inferred from a few
episodes, replayed to locate errors, repaired from counterexamples, and used directly by a planner
\citep{worldcoder,gifmcts,poeworld,patchworld,schemapaper}. Our goal is to write such a program for
an unseen environment from a short random-exploration log $\Tfit$ so a planner can solve new tasks.

Existing approaches prompt a large model anew for each environment. Since replay against the log
provides an exact and free reward, as in reinforcement learning on mathematics and code
\citep{deepseekmath,deepseekr1,coderl}, a natural alternative is to train a small open model once
across many environments. Unlike unit tests written for key cases, however, random exploration logs
are skewed, and the program is judged by a planner chaining predictions from new start states.

\begin{figure*}[t]\centering
\includegraphics[width=\textwidth]{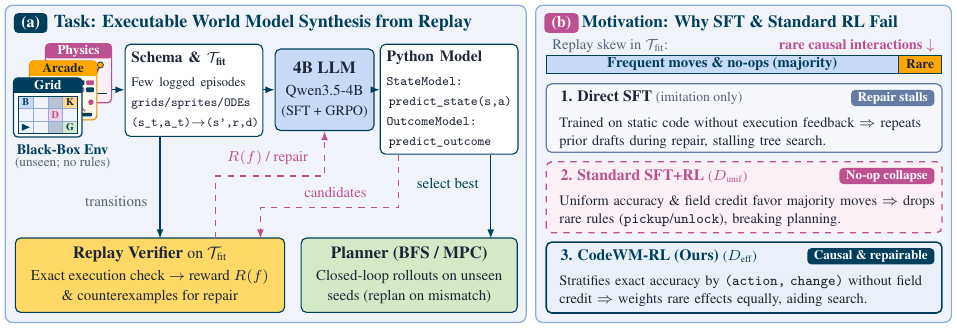}
\caption{Task and motivation. (a)~Given a few logged episodes $\Tfit$ from an unseen environment
with hidden name and rules, a 4B LLM writes a factored Python world model, checked by replay and
used by a planner on new seeds. (b)~As moves dominate the log, SFT stalls during
repair, standard SFT+RL with a uniform replay reward $D_{\text{unif}}$ learns a no-op shortcut,
and \method{} with an effect-stratified replay reward $D_{\text{eff}}$ keeps rare interactions.}
\label{fig:task}
\end{figure*}

Standard supervised fine-tuning (SFT) and RL with Group Relative Policy Optimization (GRPO)
\citep{deepseekmath} fall short. Consider the grid world in Figure~\ref{fig:task},
where an agent must pick up a key, unlock a door, and reach a goal. SFT often repeats its previous
program during repair. After GRPO with a standard replay reward, the selected program predicts
movement correctly but treats picking up, dropping, and toggling as actions without effect. It is
correct on 90.3\% of held-out transitions, yet a planner that relies on it can never open the door.
We trace such failures to three findings, each of which motivates one component of our method.
First, an exact verifier can encourage shortcuts. Interactions such as picking up keys are only
about a tenth of the log. A program that omits them loses little replay reward, so GRPO gives such
shortcuts larger advantages than interactive programs with small errors. Second, RL helps state
prediction but hurts reward prediction. Every logged step shows how the state should change, but random actions rarely trigger the goal reward, and 16
of our 24 MiniGrid training logs contain no positive reward. Replay RL therefore erodes the reward
priors that the model learned during SFT.
Third, better transition prediction does not imply better planning. The planner depends on the rare
interactions and reward events that average accuracy hides. Selecting by log fit can thus
keep programs that never predict a reward or predict it too often.

We propose \method{}, which gives each part of a factored world model the signal that can teach it.
After SFT on procedural worlds and teacher traces, Qwen3.5-4B \citep{qwen35} writes a state program
and then an outcome program. We train the state program with GRPO under an
\emph{effect-stratified} replay reward, which averages exact accuracy over groups of transitions
defined by the action and by whether the state changed, so a rare pickup counts as much as frequent
movement. The outcome program is written by the SFT adapter, which RL never updates, loaded on the
same backbone as the GRPO adapter. Finally, \emph{planner-aware selection} penalizes over-predicted
rewards and discards program pairs under which the planner can find no reward.

We evaluate on 14 Validation, 19 held-out Test, and 9 Extra-Test environments, and our
contributions are threefold. First, we show that transition-averaged replay rewards invert GRPO
advantages toward programs that ignore interactions, so every training run collapses, and that our
effect-stratified reward prevents this without environment metadata, raising Test pickup accuracy
from 1.9\% to 81.6\%. Second, keeping the SFT adapter for the outcome program raises the Validation
success of effect-stratified GRPO from 34.3\% with one shared adapter to 50.0\%, and planner-aware
selection lifts it to 52.4\%. Third, \method{} raises Qwen3.5-4B Test success from 36.3\% for SFT to
44.2\%, and success across all 33 tasks from 31.8\% to 47.7\%, 2.4 to 3.0 times that of WorldCoder
and GIF-MCTS. The gains carry over to Llama-3.1-8B with procedural-only state RL, and with reasoning
Qwen3.5-9B \method{} reaches 64.0\% on Test, above zero-shot DeepSeek-V3 671B at 61.6\%, and 88.5\% on
Extra-Test.

\section{Related Work}
\label{sec:related}

\paragraph{Neural world models.} Latent world models \citep{worldmodels,planet,dreamerv3,tdmpc2}
learn dynamics from $10^5$--$10^6$ interactions per task and cannot be repaired rule by rule,
whereas we infer a program from at most 640 transitions. Value-aware and planner-aligned models
tackle the objective mismatch between one-step fit and control \citep{vaml,objectivemismatch,muzero},
which we address in code via planner-aware selection.

\paragraph{Code world models.} Prior work prompts frontier LLMs to write world models in the
Planning Domain Definition Language \citep{guan2023pddl} or as transition code. WorldCoder \citep{worldcoder} refines programs
by Thompson sampling, and GIF-MCTS \citep{gifmcts} searches a tree of programs and introduces the
Code World Models Benchmark (CWMB). Other methods compose programmatic experts \citep{poeworld},
learn precondition--effect laws from one unguided episode \citep{onelife}, extract executable rules
\citep{walle}, repair from counterexamples \citep{patchworld,visualpatchworld}, or build simulators
agentically \citep{schemapaper,cwmggp}, and \citet{cwm} mid-train a 32B code model on Python traces.
We instead train a 4B model across worlds and run WorldCoder and GIF-MCTS on the same backbone.

\paragraph{Learning from verifiable rewards.} Verifiable execution rewards train LLMs for math
\citep{star,deepseekmath,tulu3,deepseekr1}, code \citep{coderl,stepcoder,rlef}, and iterative repair
\citep{reflexion,selfdebug}, and GRPO analyses examine its length and difficulty biases
\citep{drgrpo,dapo}. Misspecified proxy rewards invite reward hacking and shortcut learning
\citep{rewardhacking,shortcutlearning,skalse2022,pan2022misspec}, and selection on a proxy
overoptimizes it \citep{overopt}. We find both effects in replay rewards for world models. Like
focal loss \citep{focalloss}, which down-weights abundant easy examples, effect stratification
shifts weight to rare transitions, and it does so from the log alone.

\begin{figure*}[t]\centering
\includegraphics[width=\textwidth]{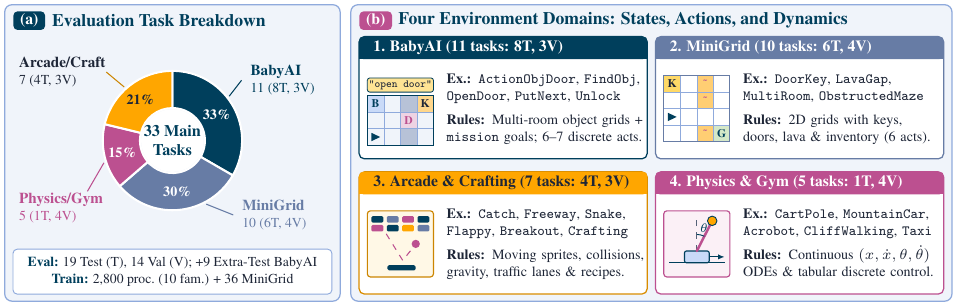}
\caption{Benchmark domains. (a)~The 33 main evaluation environments span four domains across 14
Validation and 19 Test tasks, plus 9 unseen BabyAI tasks in Extra-Test, all disjoint from the
procedural and MiniGrid training pool. (b)~Example environments, states, actions, and dynamics of
each domain.}
\label{fig:domains}
\end{figure*}

\section{Problem Definition}
\label{sec:setting}

An environment exposes a symbolic state $s$, a typed dictionary that may contain agent
coordinates, heading, carried object, a 2D grid, and a mission string. It also exposes an action set
or action bounds, a reward, and a termination flag. The model receives a \emph{schema} listing field
types and action ranges, without the environment name or its equations. It also receives an
exploration log $\Tfit$ of transitions, each with a state, action, next state, reward, and
termination flag, collected from eight random episodes of at most 80 steps and yielding between 13
and 640 transitions. The model outputs self-contained Python code that predicts the next state,
reward, and termination flag from a state and an action. It runs in a sandbox that permits only the
Python \code{math} module.

\paragraph{Benchmark domains.} As illustrated in Figure~\ref{fig:domains}, our 33 main evaluation
tasks span 11 BabyAI \citep{babyai}, 10 MiniGrid \citep{minigrid}, 7 symbolic arcade and crafting,
and 5 Gymnasium \citep{gymnasium} physics and tabular control environments, alongside 9 unseen
BabyAI tasks in Extra-Test (Table~\ref{tab:splits}), all disjoint from every training world.

\paragraph{Transition accuracy.} Programs are evaluated by replaying held-out transitions
collected with disjoint seeds, namely three object-directed exploration trajectories for each of 40
seeds for MiniGrid and BabyAI, and 40 random-action episodes otherwise. A transition is correct if the predicted next
state, reward, and termination flag all match, exactly for discrete fields and within a relative
tolerance of $10^{-3}$ for continuous fields. A program \emph{passes} the strict check, counted as
\emph{Exact}, if its accuracy is 1.0, or at least 0.95 on continuous environments.

\paragraph{Closed-loop success.} The program selected on $\Tfit$ is run by the planner of
Section~\ref{sec:planner} on 10 unseen seeds per environment, shared by all methods. An
episode succeeds if it reaches the task goal defined in Appendix~\ref{app:training}.

\section{The \method{} Framework}
\label{sec:method}

\method{} writes a world model as a state program and an outcome program, trains each with the
signal that can teach it, and selects program pairs by their use to the planner. We first describe
synthesis and planning, and then the three components that train and select the programs.

\begin{figure*}[t]\centering
\includegraphics[width=\textwidth]{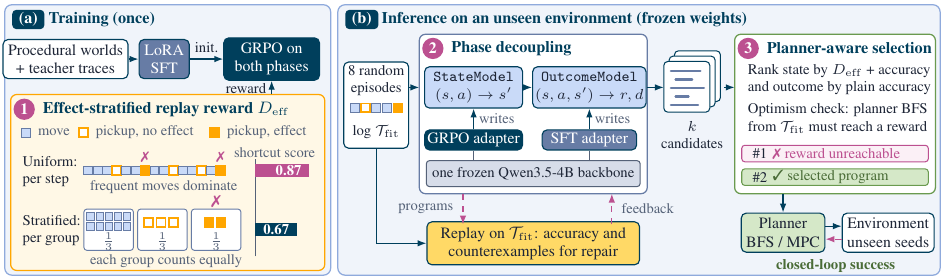}
\caption{Overview of \method{}. (a)~After SFT on procedural worlds and teacher traces, GRPO trains
one adapter on both phases, of which only the state program is used, because replay rarely
supervises rewards. \textcircled{\scriptsize 1}~$D_{\mathrm{eff}}$ weights each action--effect group
of $\Tfit$ equally, so a no-op shortcut that misses the two effective pickups, marked by crosses,
scores 0.67 rather than 0.87. (b)~\textcircled{\scriptsize 2}~One frozen backbone loads the GRPO
adapter for the state program and the SFT adapter for the outcome program.
\textcircled{\scriptsize 3}~The planner-optimism check rejects a ranked candidate whose reward the
planner cannot reach, and the planner runs the selected program in closed loop.}
\label{fig:method}
\end{figure*}

\subsection{Factored Synthesis, Repair, and Fitting}
\label{sec:factored}
We factor synthesis into two sequential programs (Figure~\ref{fig:method}).
The \emph{state program}, a \code{StateModel} class, predicts the next state with the method
\code{predict\_state(s, a)}. The \emph{outcome program}, an \code{OutcomeModel} class, predicts
reward and termination with \code{predict\_outcome(s, a, s')} and may keep memory through a
\code{reset} method for history-dependent goals. The
prompt summarizes $\Tfit$ as per-transition state differences, grouped by action for discrete
actions and sampled at action quantiles for continuous ones. Each phase runs for up to four turns
with per-field accuracy and up to six counterexamples as feedback, and we keep the turn with the
highest $\Tfit$ accuracy. Unless tree search is used, we draw four such samples per environment with
Best-of-N, for 16 calls per phase. Factoring gives each phase its own training signal
(Section~\ref{sec:decoupled}), and it also outperforms a single \code{step} function
(Appendix~\ref{app:training}). On continuous-state environments, floating-point literals in the
state program are fitted to $\Tfit$ by multi-start least squares and kept only if they improve
$\Tfit$ accuracy.

\subsection{Domain-Agnostic Planner}
\label{sec:planner}
For discrete-state environments, the planner performs breadth-first search (BFS) over predicted
states, expanding at most 900 nodes up to depth 35 with discount factor 0.99. Clock fields that
increment by one at every step are excluded from the visited-state key while retaining the memory
of the outcome program. For continuous-state environments with discrete actions, the planner uses
random-shooting model predictive control (MPC) \citep{pets} with 64 rollouts over a 35-step
horizon, repeating each action for eight steps in half of the rollouts. Whenever the predicted
state diverges from the observed state, the model resets to the observation and replans. All main
results use this \emph{revised planner}. When BFS finds no positive reward, it executes one fallback
action before replanning, and when every step carries negative reward it may end the episode early.
Appendix~\ref{app:training} compares it with the \emph{default planner}, which lacks these two rules.

\subsection{Supervised Fine-Tuning}
\label{sec:sft}
Without fine-tuning, 30\% of Qwen3.5-4B's turns on Test fail to compile. We therefore
fine-tune LoRA adapters \citep{lora} with rank $r{=}32$ and scaling $\alpha{=}64$ on all attention
and MLP projections, using 11{,}138 training examples and holding out 200 to monitor loss. Over 96\%
of the examples come from ten procedural world families, such as grid interactions, crafting, and
continuous ordinary differential equations (ODEs), with randomized parameters, permuted action indices, and exact ground-truth
programs (Appendix~\ref{app:training}). The rest are 40 verified DeepSeek-V3 teacher traces, repeated 10$\times$, from 12
MiniGrid training environments disjoint from evaluation. We train for one epoch on NVIDIA V100 GPUs
with learning rate $1.2\times10^{-4}$ and batch size 32.

\subsection{Effect-Stratified Replay Reward}
\label{sec:grpo}
From the SFT policy, we apply GRPO \citep{deepseekmath}, a critic-free variant of PPO \citep{ppo},
to synthesis and repair prompts from the procedural and MiniGrid training worlds. For each prompt, GRPO samples a group of candidate programs and
normalizes each reward by the mean and standard deviation of the group to obtain its advantage. The
reward of a state program $f$ adds a compilation bonus, a dense replay score $D(f)\in[0,1]$, and a
bonus for exact fit on $\Tfit$. On repair turns, it also rewards any accuracy gain over the previous
turn and penalizes a program identical to the previous one. On outcome prompts, it is rewarded
by outcome accuracy.

\paragraph{Why standard replay rewards favor shortcuts.}
For a set of transitions $\mathcal{S}\subseteq\Tfit$, let $\mathrm{acc}(f;\mathcal{S})$ be the
fraction that $f$ predicts exactly. Standard SFT + RL uses the \emph{uniform reward}
$D_{\text{unif}}$, which mixes $\mathrm{acc}(f;\Tfit)$ with the mean per-field accuracy on $\Tfit$,
and the \emph{action-balanced reward} also averages exact accuracy over actions. Two problems
follow. First, frequent movement and no-op steps dominate $\mathrm{acc}(f;\Tfit)$, so a program that omits rare rules loses little reward, which we call \emph{transition skew}. Second,
per-field accuracy gives partial credit for copying unchanged fields even when interactions are
wrong. Both problems shrink the reward gap between programs that model interactions and no-op
shortcuts that ignore them, until GRPO gives the shortcut the larger advantage, which we call
\emph{advantage inversion}. Action balancing does not fix this, because most interaction attempts
have no effect, so no-effect steps dominate even per-action accuracy.

\paragraph{Effect stratification without metadata.}
To give rare effects their own weight without environment labels, we partition $\Tfit$ by action
and by whether the action changed the state. Step counters change on every step, so we first
ignore \emph{clock fields}, the integer fields that increase by exactly one at every step of
$\Tfit$. Then, a step has effect label $e{=}1$ if it changes another field and $e{=}0$ otherwise,
and the steps with action $a$ and label $e$ form a group $\mathcal{T}_{a,e}$. Over non-empty groups
$\mathcal{G}$, the \emph{effect-stratified reward} averages exact accuracy without per-field credit:
\begin{equation}
D_{\text{eff}}(f) = \frac{1}{|\mathcal{G}|}\sum_{(a,e)\in\mathcal{G}} \mathrm{acc}(f;\mathcal{T}_{a,e}).
\label{eq:eff}
\end{equation}
Each group with an effect thus counts equally however rare it is, and dropping per-field credit
removes the partial credit that shortcuts rely on. Effect-stratified GRPO changes only
$D(f)$, keeping the same SFT weights, prompts, and GRPO settings (Appendix~\ref{app:training}).

\subsection{Phase Decoupling and Selection}
\label{sec:decoupled}

\paragraph{Why the outcome phase is different.}
Effect stratification needs a few examples of each rule in $\Tfit$, which the outcome program
often lacks. Its reward rule must then come from the mission text, a skill from SFT that RL erodes,
whether on the outcome program or on a shared adapter (Section~\ref{sec:phase_decoupled}).

\paragraph{Separate adapters for the two phases.}
Since the two phases use separate calls, \method{} loads two LoRA adapters on one frozen backbone.
The GRPO adapter writes only the state program, and the SFT adapter writes the outcome program,
which adds about 35\,MB of weights and no calls.

\paragraph{Planner-aware selection.}
Candidates are selected on $\Tfit$ alone, with no extra calls. State candidates are ranked by the
average of $D_{\text{eff}}(f)$
and $\mathrm{acc}(f;\Tfit)$, with shorter code winning ties. Positive rewards are rare in $\Tfit$,
so macro-averaging outcome accuracy would let one or two reward events dominate and favor programs
that predict reward too often, such as rewarding opening \emph{any} door regardless of color,
which the planner exploits. Thus, we rank outcome candidates by plain outcome accuracy on $\Tfit$,
which penalizes such false positives, and call this \emph{precision-preserving} ranking. Ties are
broken by the average accuracy over informative reward and termination events, and then by length.
When $\Tfit$ contains no goal reward, a ``dead'' pair that never predicts reward can still win and
leave the planner nothing to aim for. \emph{Planner-optimism} filtering detects this by running BFS
from the $\Tfit$ initial states. If the selected pair cannot reach any reward above the most common
value, we switch to the best near-tied state or outcome program that does
(Appendix~\ref{app:training}). \method{} denotes the full system of both adapters and this selection.

\section{Experimental Setup}
\label{sec:setup}

\begin{table}[t]\centering\footnotesize
\setlength{\tabcolsep}{3.0pt}
\caption{Training and evaluation splits (pairwise disjoint). Transition accuracy and closed-loop
control use the exact same tasks in every split (Validation and Test form the 33 main tasks).}
\label{tab:splits}
\begin{tabular}{@{}l r >{\raggedright\arraybackslash}p{4.95cm}@{}}
\toprule
Split & Tasks & Contents and role\\
\midrule
\rowcolor{groupbg}\multicolumn{3}{@{}l}{\emph{Training}}\\
Procedural & 2{,}800 & 10 procedural families for SFT and RL.\\
MiniGrid & 36 & 12 SFT and 24 RL MiniGrid tasks.\\
Distillation & 63 & MiniGrid and BabyAI tasks for frontier-distilled SFT.\\
\midrule
\rowcolor{groupbg}\multicolumn{3}{@{}l}{\emph{Evaluation}}\\
Validation & 14 & 7 grid, 3 arcade and crafting, 4 Gymnasium; method and selector design.\\
\rowcolor{oursbg}Test & 19 & 14 grid, 4 arcade, 1 Gymnasium physics; held-out main evaluation.\\
Extra-Test & 9 & 9 unseen BabyAI tasks; held-out transfer evaluation.\\
\bottomrule
\end{tabular}
\end{table}

\paragraph{Evaluation overview.}
Table~\ref{tab:splits} lists our disjoint splits over MiniGrid, BabyAI, Gymnasium
\citep{minigrid,babyai,gymnasium}, and symbolic arcade tasks; each tests transition accuracy and
control on the same tasks. Only Validation guides prompt, reward, planner, and selector design, while Test
and Extra-Test stay held out. Appendices~\ref{app:envs} and \ref{app:ext6} report the four
continuous CWMB tasks \citep{gifmcts} and zero-shot transfer to AutumnBench, MinAtar, and PDDLGym
\citep{autumnbench,minatar,pddlgym}. Our primary metric is closed-loop success on Validation and Test
under the revised planner, averaged across three GRPO runs with uncompilable drafts scored at 0\%.

\paragraph{Baselines.}
All Qwen3.5-4B \citep{qwen35} runs are non-thinking, with a 2{,}048-token cap and 16 calls per
phase across four samples and four turns. On the base model, we compare WorldCoder
\citep{worldcoder} and GIF-MCTS \citep{gifmcts}, and layer GIF-MCTS onto SFT and three-run
action-balanced GRPO, effect-stratified GRPO, and \method{}, with reward ablations sharing the SFT
adapter per Appendix~\ref{app:training}. Zero-shot references include DeepSeek-V3 671B
\citep{deepseekv3} at one call per task, plus Claude Opus 5.5 \citep{claudeopus55}, Gemini 3.1 Pro
\citep{gemini31pro}, and gpt-oss-120b \citep{gptoss} at equal budget. RQ5 adds Llama-3.1-8B-Instruct
\citep{llama3}, Qwen3.5-9B, and reasoning-mode \method{}.

\section{Results}
\label{sec:results}

We evaluate five questions: RQ1 compares training with test-time search, RQ2--RQ4 test our three
diagnoses, and RQ5 examines transfer across tasks, backbones, and reasoning mode.

\subsection{RQ1: Training versus Test-Time Search}
\label{sec:test16}

\begin{table}[t]\centering\footnotesize
\setlength{\tabcolsep}{3.0pt}
\caption{Main Qwen3.5-4B results at 16 calls per phase (splits in Table~\ref{tab:splits}).
\emph{Transition Acc.}: single-step transition accuracy on Test.
\emph{Control (\%)}: closed-loop success under the revised planner, where \emph{All} pools
Validation and Test. $^\dagger$Mean of three training runs. Per-domain SDs: Table~\ref{tab:test16_domains}
in Appendix~\ref{app:envs}. Bold: best Qwen3.5-4B.}
\label{tab:test16}
\resizebox{\columnwidth}{!}{%
\begin{tabular}{@{}l c ccc@{}}
\toprule
& Transition Acc. & \multicolumn{3}{c}{Control (\%)}\\
\cmidrule(lr){2-2}\cmidrule(lr){3-5}
Method & Test & Val & Test & All\\
\midrule
\rowcolor{groupbg}\multicolumn{5}{@{}l}{\emph{References}}\\
Random policy & -- & 12.1 & 11.1 & 11.5\\
DeepSeek-V3 671B, zero-shot & 0.981 & 60.7 & 61.6 & 61.2\\
\midrule
\rowcolor{groupbg}\multicolumn{5}{@{}l}{\emph{Qwen3.5-4B: prompted search}}\\
Qwen3.5-4B, Best-of-N & 0.553 & 10.7 & 12.1 & 11.5\\
Qwen3.5-4B + WorldCoder & 0.522 & 10.0 & 20.5 & 16.1\\
Qwen3.5-4B + GIF-MCTS & 0.559 & 15.7 & 23.2 & 20.0\\
\midrule
\rowcolor{groupbg}\multicolumn{5}{@{}l}{\emph{Qwen3.5-4B: SFT and baseline GRPO}}\\
Qwen3.5-4B SFT, Best-of-N & 0.799 & 25.7 & 36.3 & 31.8\\
\quad + GIF-MCTS & 0.760 & 30.0 & 34.7 & 32.7\\
Uniform reward, shared$^\dagger$ & 0.752 & 36.0 & 29.6 & 32.3\\
Action-bal.\ reward, shared$^\dagger$ & 0.783 & 35.7 & 27.7 & 31.1\\
\quad + GIF-MCTS$^\dagger$ & \textbf{0.810} & 34.3 & 36.8 & 35.8\\
\midrule
\rowcolor{groupbg}\multicolumn{5}{@{}l}{\emph{Qwen3.5-4B: effect-stratified GRPO and \method{}}}\\
\rowcolor{oursbg}Effect-strat., shared$^\dagger$ & 0.800 & 34.3 & 37.7 & 36.3\\
\rowcolor{oursbg}\quad + GIF-MCTS$^\dagger$ & 0.805 & 33.3 & 31.4 & 32.2\\
\rowcolor{oursbg}\textbf{Qwen3.5-4B \method{}}$^\dagger$ & 0.792 & \textbf{52.4} & \textbf{44.2} & \textbf{47.7}\\
\rowcolor{oursbg}\quad + GIF-MCTS$^\dagger$ & 0.781 & 45.7 & 36.3 & 40.3\\
\bottomrule
\end{tabular}}
\end{table}

\emph{Does training a small model outperform test-time search with the same budget?}

As Table~\ref{tab:test16} and Figure~\ref{fig:test16} in Appendix~\ref{app:envs} show, test-time
search on base Qwen3.5-4B at 16 calls per phase stalls well below trained models. Because many base
drafts fail to compile, WorldCoder and GIF-MCTS spend most of their budget on syntax. SFT lifts
compilation to 93.4\% and improves control, and \method{} reaches 2.4 and 3.0 times the overall
success of GIF-MCTS and WorldCoder. GIF-MCTS raises SFT Validation success from 25.7\% to 30.0\% but
lowers its Test success from 36.3\% to 34.7\%. On \method{}, it lowers success on both splits, since
its Test arcade gains from 37.5\% to 51.7\% do not offset its grid losses. The four models with higher
Test transition accuracy than \method{}, from SFT at 0.799 to action-balanced GRPO with GIF-MCTS at
0.810, all trail it by 11 to 16 points overall, previewing the accuracy--planning gap in RQ4.

\begin{figure*}[t]\centering
\includegraphics[width=\textwidth]{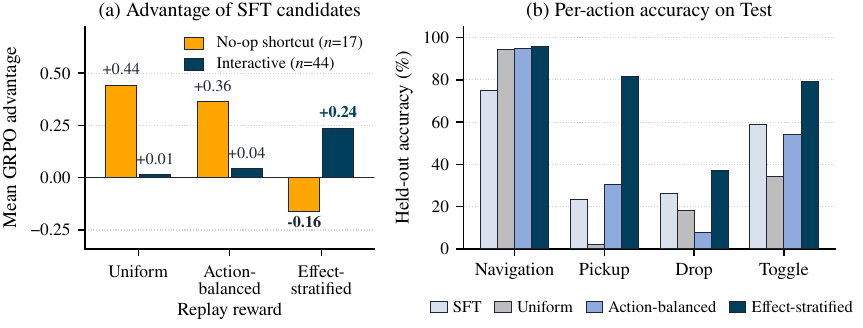}
\caption{No-op collapse and its resolution. (a)~Mean GRPO advantage of 17 SFT no-op shortcuts vs.\
44 interactive candidates on Test under the three replay rewards. (b)~Per-action grid accuracy on
Test, matching the four rows of Table~\ref{tab:ablation}; RL bars average three training runs.}
\label{fig:collapse}
\end{figure*}

\subsection{RQ2: Shortcuts under Replay Rewards}
\label{sec:reward}

\emph{Why does an exact replay verifier encourage shortcuts, and does effect stratification prevent
them?}

\begin{table}[t]\centering\footnotesize
\setlength{\tabcolsep}{2.2pt}
\caption{Reward ablation on Qwen3.5-4B, changing only the RL reward while keeping the SFT outcome
adapter and planner-aware selection fixed (mean of three runs). \emph{Pickup}: effective held-out
pickup accuracy (\%). \emph{Control}: closed-loop success (\%). Bold: best. Full results:
Table~\ref{tab:ablation_full} in Appendix~\ref{app:analysis}.}
\label{tab:ablation}
\resizebox{\columnwidth}{!}{%
\begin{tabular}{@{}l cc cc c@{}}
\toprule
& \multicolumn{2}{c}{Validation} & \multicolumn{2}{c}{Test} & All\\
\cmidrule(lr){2-3}\cmidrule(lr){4-5}\cmidrule(lr){6-6}
Variant & Pickup & Control & Pickup & Control & Control\\
\midrule
\rowcolor{oursbg}\textbf{\method{}} & \textbf{84.2} & \textbf{52.4} & \textbf{81.6} & \textbf{44.2} & \textbf{47.7}\\
\midrule
\quad w/ action-balanced & 38.1 & 40.5 & 30.4 & 37.7 & 38.9\\
\quad w/ uniform reward & 9.7 & 38.3 & 1.9 & 30.0 & 33.5\\
\quad w/o RL (SFT) & 30.9 & 25.7 & 23.6 & 36.3 & 31.8\\
\bottomrule
\end{tabular}}
\end{table}

\paragraph{Reward gap and advantage inversion.}
Only 8.8\% of transitions in 63 logs from 21 MiniGrid training environments trigger an object
interaction, and 11.6\% on Validation. A movement-only shortcut that omits pickup, drop, and toggle
therefore earns 0.758 of the 0.800 that the compilation bonus and dense term provide before the
exactness bonus, leaving a margin of only 0.042. Action
balancing widens this margin only to 0.066, because failed pickup attempts outnumber effective ones
three to two, whereas effect stratification widens it 3.8-fold to 0.160. With a narrow
margin, a clean shortcut outscores imperfect interactive drafts in the same GRPO group. Among SFT
candidates on Test grid worlds in Figure~\ref{fig:collapse}a, 16 of 17 shortcuts receive positive
advantage under uniform and action-balanced rewards, and effect stratification reverses the sign.

\paragraph{Preventing no-op collapse.}
Table~\ref{tab:ablation} and Figure~\ref{fig:collapse}b show the training outcome. Under the uniform
reward, every run collapses to movement-only shortcuts: late-training shortcut rates reach 51.7\%
versus 14.1\% under effect stratification, interaction accuracy nearly vanishes, and the selected
\code{DoorKey-6x6} program in Figure~\ref{fig:diff} in Appendix~\ref{app:analysis} omits every
interaction branch. Action balancing is unstable across runs. Effect stratification prevents
collapse in every run while keeping navigation intact, and single-run ablations in
Appendix~\ref{app:analysis} show that both stratification and dropping per-field credit are needed.

\subsection{RQ3: State versus Outcome Programs}
\label{sec:phase_decoupled}

\emph{Why does RL help the state program but hurt the outcome program, and does decoupling fix it?}

\begin{table}[t]\centering\footnotesize
\setlength{\tabcolsep}{2.8pt}
\caption{Phase decoupling (RQ3) and planner-aware selection (RQ4) ablation on Qwen3.5-4B under the
revised planner (control success \%, mean of three runs). Bold: best. Breakdown of both selection
checks and SFT controls: Table~\ref{tab:decoupled_full} in Appendix~\ref{app:analysis}.}
\label{tab:decoupled}
\begin{tabular}{@{}lccc@{}}
\toprule
Variant & Val & Test & All\\
\midrule
\rowcolor{oursbg}\textbf{Qwen3.5-4B \method{}} & \textbf{52.4} & \textbf{44.2} & \textbf{47.7}\\
\midrule
\quad w/o planner-aware selection & 50.0 & 33.5 & 40.5\\
\quad w/ shared RL adapter & 34.3 & 37.7 & 36.3\\
\quad w/o RL (SFT) & 25.7 & 36.3 & 31.8\\
\bottomrule
\end{tabular}
\end{table}

\paragraph{Asymmetric supervision.}
Every logged transition supervises state dynamics, but most training logs contain no reward. As
Figure~\ref{fig:asymmetry}a in Appendix~\ref{app:analysis} shows, state RL improves planning for both
Qwen3.5-4B and Qwen3.5-9B, while outcome RL falls below its SFT initialization. On reward-free logs,
outcome RL replaces mission-conditioned reward rules from SFT with generic heuristics that fit the
buffer but cannot guide the planner. A shared adapter suffers the same interference: on
\code{DoorKey-6x6}, one shared run reaches 99.6\% state accuracy yet 0\% control success because its
outcome program never predicts a goal reward.

\paragraph{Phase decoupling.}
In Table~\ref{tab:decoupled}, keeping the frozen SFT adapter for the outcome phase removes this
interference. Outcome accuracy on \code{OpenDoor} recovers to 0.96--0.99, and decoupling lifts
Validation success over a shared RL adapter from 34.3\% to 50.0\% before planner-aware selection and
overall success from 36.3\% to 47.7\% with it. Without selection, Test success stays at 33.5\%
because zero-reward pairs still win on Test logs.

\subsection{RQ4: Accuracy versus Planning}
\label{sec:selection}

\emph{Why does better transition prediction not imply better planning, and what should selection
check?}

\paragraph{Why log fit misleads the planner.}
Transition-averaged accuracy weights frequent moves over rare interactions and rewards, creating an
objective mismatch with control \citep{objectivemismatch}. In Table~\ref{tab:ablation_full} in
Appendix~\ref{app:analysis}, uniform RL raises Validation transition accuracy over SFT while pickup collapses. Ranking by $\Tfit$ fit
alone similarly lets dead zero-reward pairs win on reward-free logs such as \code{DoorKey-6x6} and
overly permissive reward rules win on \code{OpenDoor}, where the planner exploits false positives;
pooling three runs' candidates drops Validation success from 52.4\% to 47.9\%, showing proxy
overoptimization \citep{overopt}.

\paragraph{Planner-aware checks.}
Precision-preserving ranking penalizes false-positive rewards, while planner-optimism filtering runs
BFS from $\Tfit$ initial states to discard pairs with no reachable positive reward. In
Table~\ref{tab:decoupled}, adding planner-aware selection lifts decoupled Test success by 10.7 points, from 33.5\% to
44.2\%, and overall success from 40.5\% to 47.7\%. The same checks do not help SFT
(Table~\ref{tab:decoupled_full} in Appendix~\ref{app:analysis}), so selection pays off once RL
supplies strong state programs.

\subsection{RQ5: Scaling, Reasoning, and Transfer}
\label{sec:extensions}

\emph{Do the gains replicate on unseen tasks, across model families, and with reasoning-mode RL?}

\begin{figure}[t]\centering
\includegraphics[width=\columnwidth]{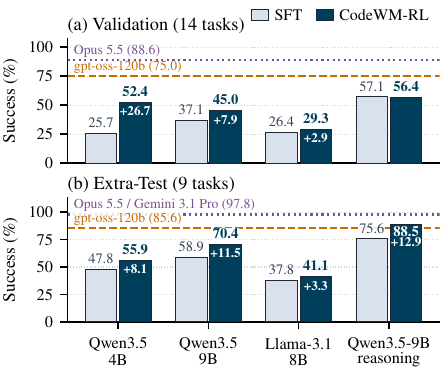}
\caption{Scaling, cross-family transfer, and reasoning-mode RL on Validation and Extra-Test under the
revised planner at 16 calls per phase. Dashed and dotted lines show zero-shot references, and all
Qwen3.5 \method{} bars are three-run means. Full results: Table~\ref{tab:extensions_full} in
Appendix~\ref{app:extensions}.}
\label{fig:extensions}
\end{figure}

Figure~\ref{fig:extensions} tests transfer with frozen checkpoints and selectors. On Extra-Test,
\method{} beats SFT on every backbone, including Llama-3.1-8B, where state RL runs on procedural worlds
only because MiniGrid logs erase its SFT interaction templates. On Test, two runs of reasoning-mode Qwen3.5-9B \method{} reach 64.2\% and 63.7\%,
above trace-SFT at 57.9\% and zero-shot DeepSeek-V3 671B at 61.6\%, which uses one call per task
against our 16 per phase. On Extra-Test, all three runs beat trace-SFT and average 88.5\%. On
Validation, the three-run mean of 56.4\% sits 0.7 points below trace-SFT because one run falls to
40.0\% as outcome updates shorten \code{CartPole} reasoning. Distilling frontier programs into SFT
adds priors when a frontier teacher is available (Appendix~\ref{app:extensions}).

\section{Discussion and Conclusion}
\label{sec:discussion}

Learning executable world models from exploration logs faces skewed transitions, sparse rewards, and
a gap between log fit and planning. \method{} addresses them with effect-stratified rewards, phase
decoupling, and planner-aware selection, and outperforms SFT and test-time search at equal budget.
Remaining errors point to multi-room horizons, unseen mission-grounded rewards, and coupled ODEs.
More broadly, objective mismatch \citep{objectivemismatch} and proxy overoptimization \citep{overopt}
carry over to reinforcement learning with verifiable rewards: when code generators train on passive
exploration traces rather than unit tests, rewards and selection must reflect downstream planning
rather than trace likelihood.

\section*{Limitations}\label{sec:limitations}
Our environments are deterministic and expose compact symbolic state dictionaries, so extending
\method{} to stochastic dynamics or pixel observations would require probabilistic programs
\citep{onelife} or an object-centric front end \citep{slotattention,ocatari}. Because
training centers on grid and procedural worlds, zero-shot transfer to unfamiliar external mechanics
remains limited, as shown in Appendix~\ref{app:ext6}. Closed-loop control uses short-horizon BFS and
random-shooting MPC over discrete actions, leaving long-horizon tasks such as \code{MountainCar}
and continuous-action control for future work. Zero-shot frontier models still lead our trained
students on Validation, and the Llama-3.1-8B results and several appendix ablations come from single
runs. Finally, because random exploration rarely observes goal rewards, the outcome program relies
on SFT priors rather than replay RL.

\section*{Ethical Considerations and Reproducibility}
All experiments use public simulation benchmarks, namely MiniGrid and BabyAI under Apache-2.0,
Gymnasium under MIT, and MinAtar under GPL-3.0, together with open-weight Qwen3.5 models and
Llama-3.1-8B-Instruct under the Llama 3.1 Community License. No human subjects or personal data are
involved. All generated programs run in a restricted sandbox with per-step timeouts. Experiments are conducted on 32\,GB NVIDIA V100 and 96\,GB NVIDIA H20 GPUs, with an estimated total
computational budget of roughly 1{,}760 V100 GPU-hours and 100 H20 GPU-hours across all training,
ablation, and evaluation runs (Appendix~\ref{app:training}). All code, reward functions, environment splits, and analysis scripts are publicly released:
\begin{itemize}[leftmargin=1.2em]
  \raggedright
  \item \textbf{Code:} \url{https://github.com/HKBU-KnowComp/CodeWM-RL}
  \item \textbf{Datasets \& evaluation logs:} \url{https://huggingface.co/datasets/HKBU-KnowComp/CodeWM-RL}
  \item \textbf{LoRA checkpoints:} \url{https://huggingface.co/HKBU-KnowComp/CodeWM-RL}
\end{itemize}

\bibliography{custom}

\clearpage
\appendix

\section{Implementation and Setup}
\label{app:training}

This appendix details the training worlds, metrics, synthesis and planning settings, and the GRPO
and search-baseline configurations used throughout the paper.

\subsection{Splits, Worlds, and Metrics}

All evaluation arcade tasks, namely \code{Pong}, \code{Breakout}, \code{Catch}, \code{Flappy}, \code{Snake},
and \code{Freeway}, use compact symbolic state dictionaries, so we generate training worlds directly as
self-contained Python programs. Across ten families, the generator samples 280 deterministic worlds per
family for 2{,}800 worlds in total:
\begin{itemize}[leftmargin=1.2em]
  \item \code{arcade\_phys} covers paddle-catcher, ricochet targets, and 2D dodgers, while
        \code{cont\_ode} covers cart-slide, hill-car, and 2D thrusters.
  \item \code{grid\_interact} models walls, hazards, crates, keys, and doors; \code{comp\_grid}
        recombines movement, schema, and outcome rules; and \code{dual\_obj\_grid} adds dual-object
        grid interactions.
  \item \code{gather\_craft} models resource gathering and recipes, \code{state\_machine} models
        counters, registers, and modes, \code{memory\_seq} models latches and sequence triggers,
        \code{lang\_mission} tests multi-phrasing goals, and \code{encoded\_state} covers 1D cliff
        indices and mixed-radix delivery.
\end{itemize}
Each world randomizes action indices, board dimensions, constants, field names, and transition equations.
Before export, its reference \code{StateModel} and \code{OutcomeModel} must score 1.000 on the world's
own logs, and one repair example per phase is created by mutating its abstract syntax tree (AST).

Unit tests verify zero environment-ID overlap between the training pools, comprising 12 SFT MiniGrid,
24 RL MiniGrid, and 63 distillation worlds, and every evaluation suite in Table~\ref{tab:splits}. The
distillation split also excludes all evaluation BabyAI family stems, procedural mission templates filter
out MiniGrid and BabyAI phrasings, and models never see environment names or rule text.

Extra-Test consists of nine held-out BabyAI levels: \code{GoToRedBallGrey}, \code{GoToLocalS6N4},
\code{GoToObjS6-v1}, \code{PickupDist}, \code{OpenRedDoor}, \code{OpenDoorColor},
\code{OpenTwoDoors}, \code{UnlockLocal}, and \code{KeyInBox}. Hyperparameters, checkpoints, and
selection rules were frozen on Validation before running Extra-Test.

An episode counts as a success when return reaches at least 100 on \code{CartPole}, the goal is reached
before timeout on \code{MountainCar} and \code{Acrobot}, return stays above $-50$ without falling on
\code{CliffWalking}, and return is positive on every other environment. All Qwen3.5-4B runs sample at temperature 0.6.
Qwen3.5-4B and non-thinking Qwen3.5-9B experiments run on 32\,GB NVIDIA V100 GPUs, while reasoning-mode
Qwen3.5-9B and Llama-3.1-8B experiments run on 96\,GB NVIDIA H20 GPUs. Candidate replay enforces a 1\,s
per-step timeout and aborts after three timeouts. \emph{Compile} is the fraction of turns that import
and expose the required method; \emph{copy} is the fraction of repair turns identical to the previous
turn. Per-action accuracy in Table~\ref{tab:ablation} replays each sample's selected state program on
held-out grid transitions: 99{,}496 navigation, 3{,}720 effective pickup, 2{,}520 effective drop, and
2{,}556 effective toggle steps on Validation, and 271{,}424, 7{,}736, 6{,}764, and 6{,}232 on Test.

\paragraph{Compute budget and software stack.}
On 32\,GB NVIDIA V100 GPUs, one epoch of four-GPU SFT takes 7.3\,h ($\approx$29 GPU-hours) for
Qwen3.5-4B, 8.2\,h ($\approx$33 GPU-hours) for Qwen3.5-9B, and 9.7\,h ($\approx$39 GPU-hours) for
Qwen3.5-9B reasoning-trace SFT; a 100-update single-GPU GRPO run averages 7.2\,h for Qwen3.5-4B and
10.8\,h for non-thinking Qwen3.5-9B, and a 16-call suite evaluation takes roughly 3\,h per split.
Across all logged runs, ablations, and evaluations, total V100 usage is approximately 1{,}760
GPU-hours ($\approx$250 for SFT, $\approx$440 across 63 GRPO runs, and $\approx$1{,}070 for
evaluation probes), plus an estimated $\approx$100 GPU-hours on 96\,GB NVIDIA H20 GPUs for
reasoning-mode Qwen3.5-9B GRPO, Llama-3.1-8B-Instruct training, and their evaluations.
Training and evaluation run on Python 3.11.13 with PyTorch 2.5.1, Hugging Face \code{transformers}
5.17.0, \code{peft} 0.13.2, and NumPy 1.26.4. Continuous constant fitting uses SciPy 1.12.0
(\code{scipy.optimize.least\_squares}, trust-region reflective \code{trf}, tolerances $10^{-10}$,
maximum 60 function evaluations across four initializations). Environment simulation uses
\code{gymnasium} 1.3.0 (with \code{mujoco} 3.13.0 for CWMB), \code{minigrid} 3.1.0 (covering
MiniGrid and BabyAI), unmodified \code{MinAtar} 1.0.15 with \code{sticky\_action\_prob=0.0} and
\code{difficulty\_ramping=False}, unmodified \code{pddlgym} 0.0.7, and the \code{Autumn.cpp}
interpreter for AutumnBench. All transition-accuracy and closed-loop control metrics use custom
deterministic Python evaluators rather than external NLP evaluation packages.

\subsection{Synthesis and Planning}

On six Validation environments with $k{=}4$ samples, splitting synthesis into separate state and outcome
phases raises base 4B accuracy from 0.489 for a monolithic \code{step} function to 0.588. On Qwen3.5-9B
with native reasoning at the same eight-call total budget, allocating four calls per phase rather than
eight to \code{step}, factored programs reach 25.7\% Validation success compared with 18.6\% for a single
\code{step} function under identical $\Tfit$ selection. Best-sample fit across the 14 Validation
environments also increases from 0.684 to 0.714, driven mainly by \code{CartPole} rising from 0\% to
90\% and \code{Breakout} rising from 0\% to 30\%. Post-hoc constant fitting lifts \code{MountainCar}
transition accuracy from 0.068 to 1.000 and \code{CartPole} from 0.000 to 0.927.

For the simulator bound, we swap out the synthesized model for a private environment copy reset to the
episode seed and replayed through the executed action prefix at each planner query, eliminating model
error. Relative to the default planner, the revised planner makes two changes. First, when BFS finds no
positive reward or winning terminal, it executes only the first step of the fallback plan before
replanning. Second, when non-terminal steps carry negative reward, it prefers a terminal path if its
return beats the best surviving path plus the smallest observed step penalty times search depth.
Table~\ref{tab:oracle} compares both planners. These two rules lift the simulator bound from 72.1\% to
91.4\% by solving \code{Breakout}, \code{Pong}, and \code{CliffWalking}, leaving only
\code{MountainCar} beyond the 35-step horizon and partial success on \code{UnlockPickup}. Under the
revised planner, \method{} solves every \code{Breakout} and \code{Pong} episode and moves from 50.5\%
to 52.4\% on Validation, though \code{OpenDoorsOrderN2} drops from 70.0\% to 23.3\%.

\begin{table}[t]\centering\footnotesize
\setlength{\tabcolsep}{4pt}
\caption{Validation success (\%) when planning with the real simulator (zero divergence) and with
\method{}'s synthesized models (mean of three training runs), under the default and revised
planners across 10 unseen seeds per environment. Bold: higher planner score per pair.}
\label{tab:oracle}
\begin{tabularx}{\columnwidth}{@{}Xcccc@{}}
\toprule
& \multicolumn{2}{c}{Simulator} & \multicolumn{2}{c}{\method{}}\\
\cmidrule(lr){2-3}\cmidrule(lr){4-5}
Environment & Default & Revised & Default & Revised\\
\midrule
\rowcolor{groupbg}\multicolumn{5}{@{}l}{\emph{Arcade and crafting}}\\
\code{Pong} & 40 & \textbf{100} & 40.0 & \textbf{100.0}\\
\code{Breakout} & 10 & \textbf{100} & 70.0 & \textbf{100.0}\\
\code{Crafting} & 100 & 100 & 100.0 & 100.0\\
\rowcolor{groupbg}\multicolumn{5}{@{}l}{\emph{Gymnasium}}\\
\code{CliffWalking} & 0 & \textbf{100} & 0.0 & 0.0\\
\code{Taxi} & 100 & 100 & 0.0 & 0.0\\
\code{CartPole} & 100 & 100 & 100.0 & 100.0\\
\code{MountainCar} & 0 & 0 & 0.0 & 0.0\\
\rowcolor{groupbg}\multicolumn{5}{@{}l}{\emph{MiniGrid and BabyAI}}\\
\code{UnlockPickup} & 60 & \textbf{80} & 0.0 & 0.0\\
\code{Fetch-6x6-N2} & 100 & 100 & 100.0 & 100.0\\
\code{RedBlueDoors-6x6} & 100 & 100 & 43.3 & 43.3\\
\code{PutNear-6x6-N2} & 100 & 100 & \textbf{20.0} & 10.0\\
\code{OpenDoorsOrderN2} & 100 & 100 & \textbf{70.0} & 23.3\\
\code{GoToLocal} & 100 & 100 & 93.3 & 93.3\\
\code{PickupLoc} & 100 & 100 & \textbf{70.0} & 63.3\\
\midrule
\rowcolor{oursbg}\textbf{Mean} & 72.1 & \textbf{91.4} & 50.5 & \textbf{52.4}\\
\bottomrule
\end{tabularx}
\end{table}

\paragraph{Planner-optimism filtering.}
If BFS from the $\Tfit$ initial states finds no reward above the modal value under the chosen
state--outcome pair, we hold the outcome program fixed and switch to the highest-scoring state
program within 0.05 of the top score that does reach such a reward, provided the outcome program
averages at least 0.90 on informative reward and termination events. Otherwise we select the best
outcome program reaching an above-modal reward, or fall back to switching the other phase.

\subsection{GRPO and Search Baselines}

GRPO starts from the SFT LoRA adapter and trains with group size 6, KL penalty 0.04, and learning rate
$1.5\times10^{-5}$ for 100 updates with nonzero reward variance. Prompts
are drawn 65\% from procedural worlds and 35\% from 24 MiniGrid training environments. The state reward
in Section~\ref{sec:grpo} weights compilation by 0.1, the dense term $D(f)$ by 0.7, and exact fit by 0.2;
repair turns add $0.35\max(0,\Delta\mathrm{acc})$ and subtract 0.25 if the AST is unchanged. Writing
$\mathrm{field}$ for mean per-field accuracy on $\Tfit$ and $\mathrm{act}$ for mean per-action exact
accuracy, the dense term $0.7\,D(f)$ for the uniform (Uni.), action-balanced (Act.), action-balanced
without field credit (Act.$-$FC), and effect-stratified with field credit (Eff.$+$FC) rewards is:
\begin{align*}
  \text{Uni.:} &\;\; 0.3\,\mathrm{field} + 0.4\,\mathrm{acc}(f;\Tfit),\\
  \text{Act.:} &\;\; 0.2\,\mathrm{field} + 0.2\,\mathrm{acc}(f;\Tfit) + 0.3\,\mathrm{act},\\
  \text{Act.$-$FC:} &\;\; 0.7\,\mathrm{act},\\
  \text{Eff.$+$FC:} &\;\; 0.2\,\mathrm{field} + 0.5\,D_{\text{eff}}.
\end{align*}
Outside grid worlds, the clock detector from Section~\ref{sec:grpo} flags step counters such as
\code{t} in \code{Breakout} and \code{Crafting} and the monotonically decreasing \code{by} coordinate
in \code{Pong} and \code{Catch}, and detects no clocks in CWMB, \code{Freeway}, \code{Snake}, or
\code{Flappy}. Across these non-grid games, 64\%--89\% of transitions change at least one non-clock field.

\paragraph{Qwen3.5-9B training on 32\,GB V100s.}
Materializing fp32 logits over Qwen3.5's 248k vocabulary on long sequences exceeds 32\,GB. Both SFT and
GRPO therefore replace the output head with an identity layer and apply the frozen \code{lm\_head} to
the final hidden states in 512-token gradient-checkpointed chunks, which is numerically exact. Under
this setup, SFT peaks at 30.1\,GiB on 6{,}144-token sequences, reaching a validation loss of 0.0032
compared with 0.0028 for Qwen3.5-4B and raising Qwen3.5-9B Validation transition accuracy from 0.537 to 0.768. GRPO caps
sequence length at 6{,}400 tokens, compared with 7{,}000 for Qwen3.5-4B, and completes with zero skipped groups
at 31.2\,GiB peak memory.

\paragraph{Search baselines.}
WorldCoder and GIF-MCTS use the same factored prompts, diff summaries, constant fitter, sandbox, and
16-call phase budget as Best-of-N with $k{=}4$ samples over four turns. WorldCoder keeps a
$\mathrm{Beta}(\alpha_i,\beta_i)$ posterior per candidate updated with $\Tfit$ accuracy and picks
between refining a sampled program and drafting a new one via Thompson sampling. GIF-MCTS runs
progressive-widening upper confidence bounds for trees (UCT) with exploration constant $c{=}1.0$ and \code{generate}, \code{fix}, and
\code{improve} moves. For continuous-action tasks such as \code{Pendulum} and \code{Spring}, actions are
summarized by their bounds and 12 quantile-spaced transitions to keep prompts within GPU memory.

\FloatBarrier
\section{Extended Benchmark Results}
\label{app:envs}

This appendix breaks down the main Test results by domain and training run, analyzes tree search
on trained models, and reports CWMB results per environment.

\subsection{Test Breakdown and Tree Search}

GIF-MCTS lowers SFT Test success from 36.3\% to 34.7\% because SFT copies its previous draft on
43.5\% of repair turns, burning tree expansions. GRPO cuts this copy rate below 7\%, allowing GIF-MCTS
to raise action-balanced GRPO from 27.7\% to 36.8\% across three runs, scoring 44.7\%, 29.5\%, and
36.3\%. On effect-stratified GRPO, however, GIF-MCTS drops Test success from 37.7\% to 31.4\% with a
shared adapter and from 44.2\% to 36.3\% with \method{}, leaving Best-of-N with \method{} as the
strongest Qwen3.5-4B setup.

\begin{figure*}[tp]\centering
\includegraphics[width=\textwidth]{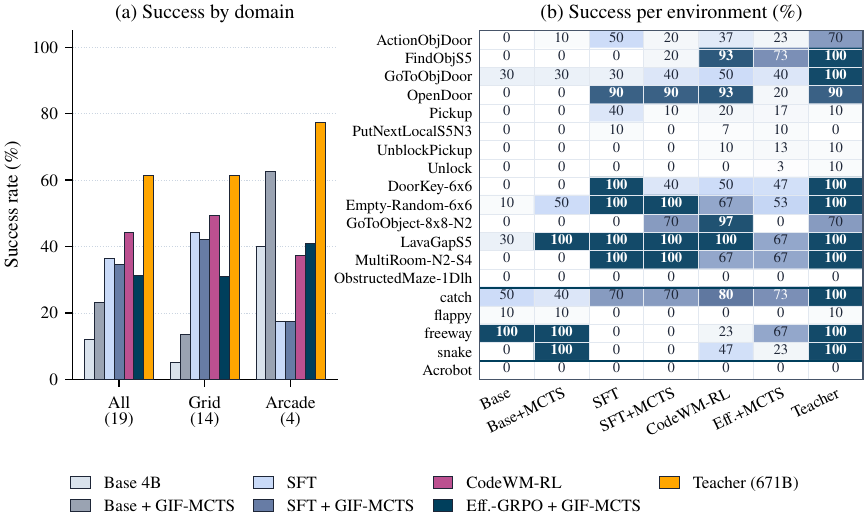}
\caption{Closed-loop control on Test under the revised planner, with 10 unseen seeds per
environment. (a)~Mean success by domain. (b)~Success (\%) per environment. \method{} and Eff.+MCTS,
the shared effect-stratified GRPO with GIF-MCTS, are means of three training runs.}
\label{fig:test16}
\end{figure*}

Across domains in Figure~\ref{fig:test16} and Table~\ref{tab:test16_domains}, \method{} reaches 49.3\%
on grid tasks, the highest of any Qwen3.5-4B model. Grid-heavy SFT pulls arcade success down from 40.0\% to
17.5\%, whereas effect-stratified GRPO recovers arcade performance to 50.8\% with a shared adapter and
37.5\% with \method{}. Prompted search on the base model still leads on arcade tasks, while all 4B
models remain near zero on coupled ODEs. On CWMB under the default planner, reported in
Table~\ref{tab:cwmb9}, effect-stratified GRPO reaches 18.0\% discrete control success compared with
2.0\% for the base model.

\begin{table}[t]\centering\footnotesize
\setlength{\tabcolsep}{3.0pt}
\caption{CWMB \citep{gifmcts} (nine deterministic Gymnasium tasks: five shared with Validation and
Test and four continuous-action ODEs), Qwen3.5-4B.
\emph{Trans.}/\emph{Exact}: all 9 tasks; \emph{Compile}: turn compile rate; \emph{Control}: 5
discrete tasks under the default planner. GRPO rows are single runs. Bold: best.}
\label{tab:cwmb9}
\begin{tabularx}{\columnwidth}{@{}Xcccc@{}}
\toprule
Method & Trans. & Exact & Compile & Control\\
\midrule
Base 4B, Best-of-N & 0.263 & 0/9 & 70.8\% & 2.0\%\\
Base 4B + GIF-MCTS & 0.148 & 0/9 & 57.5\% & 0.0\%\\
\midrule
Action-bal.\ GRPO & \textbf{0.350} & \textbf{1/9} & \textbf{100.0\%} & 0.0\%\\
\rowcolor{oursbg}\textbf{Effect-strat.\ GRPO} & 0.284 & \textbf{1/9} & 96.3\% & \textbf{18.0\%}\\
\bottomrule
\end{tabularx}
\end{table}

\begin{table*}[tp]\centering\footnotesize
\setlength{\tabcolsep}{6pt}
\caption{Per-domain Test results for the rows of Table~\ref{tab:test16}. Transition accuracy:
$\Tfit$-selected single-step accuracy on the 14 grid-world, 4 arcade, and all 19 Test environments.
Control: success (\%) on the same task groups under the revised planner, as mean $\pm$ SD over 10
evaluation seeds, pooled over three training runs where noted. The remaining task, \code{Acrobot},
scores 1.000 transition accuracy for DeepSeek-V3, 0.000 for all Qwen3.5-4B models, and 0\% control in
every row. \method{} rows pair the GRPO state adapter with the SFT outcome adapter. Per-run scores and
cross-run SD: Table~\ref{tab:per_seed}. Bold: best Qwen3.5-4B.}
\label{tab:test16_domains}
\begin{tabularx}{\textwidth}{@{}X rrr c rrr@{}}
\toprule
& \multicolumn{3}{c}{Transition Accuracy} & & \multicolumn{3}{c}{Control Success (\%)}\\
\cmidrule(lr){2-4}\cmidrule(l){6-8}
Method & Grid & Arcade & All & & Grid & Arcade & All\\
\midrule
\rowcolor{groupbg}\multicolumn{8}{@{}l}{\emph{References}}\\
Random policy & -- & -- & -- & & \pmsd{5.0}{4.8} & \pmsd{35.0}{21.1} & \pmsd{11.1}{7.2}\\
DeepSeek-V3 671B, zero-shot & 0.982 & 0.976 & 0.981 & & \pmsd{61.4}{6.0} & \pmsd{77.5}{7.9} & \pmsd{61.6}{5.0}\\
\midrule
\rowcolor{groupbg}\multicolumn{8}{@{}l}{\emph{Qwen3.5-4B: prompted search}}\\
Qwen3.5-4B, Best-of-N & 0.551 & 0.697 & 0.553 & & \pmsd{5.0}{5.9} & \pmsd{40.0}{12.9} & \pmsd{12.1}{5.6}\\
Qwen3.5-4B + WorldCoder & 0.506 & \textbf{0.710} & 0.522 & & \pmsd{9.3}{3.5} & \pmsd{\textbf{65.0}}{12.9} & \pmsd{20.5}{4.6}\\
Qwen3.5-4B + GIF-MCTS & 0.577 & 0.635 & 0.559 & & \pmsd{13.6}{6.3} & \pmsd{62.5}{13.2} & \pmsd{23.2}{4.4}\\
\midrule
\rowcolor{groupbg}\multicolumn{8}{@{}l}{\emph{Qwen3.5-4B: direct SFT}}\\
Qwen3.5-4B SFT, Best-of-N & 0.970 & 0.397 & 0.799 & & \pmsd{44.3}{8.1} & \pmsd{17.5}{12.1} & \pmsd{36.3}{6.3}\\
Qwen3.5-4B SFT + GIF-MCTS & 0.900 & 0.458 & 0.760 & & \pmsd{42.1}{8.6} & \pmsd{17.5}{12.1} & \pmsd{34.7}{6.2}\\
\midrule
\rowcolor{groupbg}\multicolumn{8}{@{}l}{\emph{Qwen3.5-4B: SFT + GRPO with transition- or action-averaged reward}}\\
Uniform reward, 3 runs & 0.948 & 0.251 & 0.752 & & \pmsd{31.2}{8.3} & \pmsd{31.7}{20.7} & \pmsd{29.6}{7.9}\\
Action-balanced reward, 3 runs & 0.953 & 0.380 & 0.783 & & \pmsd{30.2}{10.7} & \pmsd{25.8}{15.4} & \pmsd{27.7}{7.4}\\
Action-balanced + GIF-MCTS, 3 runs & 0.958 & 0.494 & \textbf{0.810} & & \pmsd{39.3}{9.7} & \pmsd{37.5}{17.1} & \pmsd{36.8}{8.5}\\
\midrule
\rowcolor{groupbg}\multicolumn{8}{@{}l}{\emph{Qwen3.5-4B: effect-stratified GRPO and \method{}}}\\
\rowcolor{oursbg}Effect-strat.\ GRPO, shared, 3 runs & \textbf{0.974} & 0.389 & 0.800 & & \pmsd{36.7}{13.4} & \pmsd{50.8}{15.4} & \pmsd{37.7}{11.0}\\
\rowcolor{oursbg}\textbf{Qwen3.5-4B \method{}, 3 runs} & 0.971 & 0.363 & 0.792 & & \pmsd{\textbf{49.3}}{10.5} & \pmsd{37.5}{18.3} & \pmsd{\textbf{44.2}}{8.1}\\
\rowcolor{oursbg}Effect-strat.\ + GIF-MCTS, 3 runs & 0.962 & 0.457 & 0.805 & & \pmsd{31.0}{9.3} & \pmsd{40.8}{18.0} & \pmsd{31.4}{6.4}\\
\rowcolor{oursbg}Qwen3.5-4B \method{} + GIF-MCTS, 3 runs & 0.970 & 0.313 & 0.781 & & \pmsd{34.5}{9.8} & \pmsd{51.7}{23.6} & \pmsd{36.3}{6.4}\\
\bottomrule
\end{tabularx}
\end{table*}

\subsection{CWMB and Paired Differences}

Tables~\ref{tab:cwmb9} and \ref{tab:cwmb9_envs} report aggregate and per-environment numbers on the
nine deterministic Gymnasium tasks of CWMB.

\begin{table*}[tp]\centering\footnotesize
\setlength{\tabcolsep}{4.5pt}
\caption{Per-environment results on CWMB \citep{gifmcts} (9 deterministic Gymnasium tasks).
(a)~Single-step transition accuracy of the $\Tfit$-selected program across all 9 tasks ($^*$: passes
strict check). (b)~Closed-loop episode return (\emph{Ret.}) and success rate (\emph{Succ.}, \%) on
the 5 discrete-action tasks under the default planner. MCTS = GIF-MCTS; Action-bal.\ and
Effect-strat.\ GRPO are single runs. Bold: best per row.}
\label{tab:cwmb9_envs}
\begin{tabularx}{\textwidth}{@{}X*{8}{>{\raggedleft\arraybackslash}p{1.05cm}}@{}}
\toprule
Environment & \multicolumn{2}{c}{Base Qwen3.5-4B} & \multicolumn{2}{c}{Base + MCTS} & \multicolumn{2}{c}{Action-bal.\ GRPO} & \multicolumn{2}{c}{Effect-strat.\ GRPO}\\
\midrule
\rowcolor{groupbg}\multicolumn{9}{@{}l}{\emph{(a) Single-step transition accuracy (all 9 tasks)}}\\
\code{CliffWalking-v0} & \multicolumn{2}{c}{0.773} & \multicolumn{2}{c}{0.742} & \multicolumn{2}{c}{\textbf{0.902}} & \multicolumn{2}{c}{0.302}\\
\code{Taxi-v3} & \multicolumn{2}{c}{\textbf{0.540}} & \multicolumn{2}{c}{0.539} & \multicolumn{2}{c}{0.323} & \multicolumn{2}{c}{0.330}\\
\code{CartPole-v1} & \multicolumn{2}{c}{0.072} & \multicolumn{2}{c}{0.000} & \multicolumn{2}{c}{\textbf{0.949}} & \multicolumn{2}{c}{0.937}\\
\code{MountainCar-v0} & \multicolumn{2}{c}{0.038} & \multicolumn{2}{c}{0.038} & \multicolumn{2}{c}{0.980$^*$} & \multicolumn{2}{c}{\textbf{0.982}$^*$}\\
\code{Acrobot-v1} & \multicolumn{2}{c}{0.000} & \multicolumn{2}{c}{0.000} & \multicolumn{2}{c}{0.000} & \multicolumn{2}{c}{0.000}\\
\midrule
\code{Pendulum-v1} & \multicolumn{2}{c}{0.000} & \multicolumn{2}{c}{0.000} & \multicolumn{2}{c}{0.000} & \multicolumn{2}{c}{0.000}\\
\code{MountainCarContinuous-v0} & \multicolumn{2}{c}{\textbf{0.942}} & \multicolumn{2}{c}{0.013} & \multicolumn{2}{c}{0.000} & \multicolumn{2}{c}{0.000}\\
\code{InvertedPendulum-v4} & \multicolumn{2}{c}{\textbf{0.007}} & \multicolumn{2}{c}{0.002} & \multicolumn{2}{c}{0.000} & \multicolumn{2}{c}{0.000}\\
\code{InvertedDoublePendulum-v4} & \multicolumn{2}{c}{0.000} & \multicolumn{2}{c}{0.000} & \multicolumn{2}{c}{0.000} & \multicolumn{2}{c}{0.000}\\
\midrule
\rowcolor{groupbg}\multicolumn{9}{@{}l}{\emph{(b) Closed-loop control on the 5 discrete-action tasks (default planner)}}\\
& Ret. & Succ. & Ret. & Succ. & Ret. & Succ. & Ret. & Succ.\\
\cmidrule(lr){2-3}\cmidrule(lr){4-5}\cmidrule(lr){6-7}\cmidrule(l){8-9}
\code{CliffWalking-v0} & $-$367 & 0 & $-$367 & 0 & $-$832 & 0 & \textbf{$-$80} & 0\\
\code{Taxi-v3} & \textbf{$-$80} & 0 & \textbf{$-$80} & 0 & $-$347 & 0 & $-$301 & 0\\
\code{CartPole-v1} & 80.0 & 10 & 23.5 & 0 & 16.6 & 0 & \textbf{187.7} & \textbf{90}\\
\code{MountainCar-v0} & $-$200 & 0 & $-$200 & 0 & $-$200 & 0 & $-$200 & 0\\
\code{Acrobot-v1} & $-$200 & 0 & $-$200 & 0 & $-$200 & 0 & $-$200 & 0\\
\bottomrule
\end{tabularx}
\end{table*}

Under the revised planner and planner-aware selection, taking three-run means for all GRPO arms, the
paired closed-loop success gains in percentage points are as follows:
\begin{itemize}[leftmargin=1.2em]
  \item \textbf{Test:} \method{} improves over base Qwen3.5-4B by $+32.1$, Base + WorldCoder by $+23.7$, Base +
        GIF-MCTS by $+21.1$, and SFT by $+7.9$; against shared-adapter GRPO, it gains $+14.6$ over the
        uniform reward, $+16.5$ over the action-balanced reward, and $+6.5$ over the effect-stratified
        reward.
  \item \textbf{Validation and all 33 tasks:} \method{} gains $+26.7$ over SFT and $+16.4$ over shared
        uniform GRPO on Validation, and $+15.9$ and $+15.4$ respectively across all 33 environments.
  \item \textbf{Tree search and arcade:} On Test tree search, shared effect-stratified GRPO with
        GIF-MCTS trails SFT with GIF-MCTS by $-3.3$ while beating Base with GIF-MCTS by $+8.2$, and
        action-balanced GRPO with GIF-MCTS beats SFT with GIF-MCTS by $+2.1$. On Test arcade tasks, SFT
        drops $-22.5$ below base Qwen3.5-4B, and \method{} recovers $+20.0$ over SFT.
\end{itemize}
Across the three training runs, uniform GRPO produces late-training shortcut rates of 56.4\%, 35.5\%,
and 63.3\%, and action-balanced GRPO produces Test pickup accuracies of 60.3\%, 8.5\%, and 22.3\%.
Table~\ref{tab:per_seed} lists closed-loop success per training run and the sample standard deviation
across runs for the multi-run configurations under the revised planner, complementing the
evaluation-seed variability in Table~\ref{tab:test16_domains}. Every \method{} run beats SFT on Validation
and Test except one Test run, which scores 35.8\% against 36.3\%.

\begin{table*}[tp]\centering\footnotesize
\setlength{\tabcolsep}{5pt}
\caption{Closed-loop success (\%) per training run and the mean $\pm$ sample standard deviation across
independent GRPO runs, under the revised planner and planner-aware selection. Each entry averages over
10 unseen evaluation seeds per environment across Validation (14 tasks), Test (19 tasks), or Extra-Test
(9 tasks). Reasoning \method{} on Test reports two training runs and all other rows report three.}
\label{tab:per_seed}
\begin{tabularx}{\textwidth}{@{}X l r r r r@{}}
\toprule
Method & Split & Run 1 & Run 2 & Run 3 & Mean $\pm$ SD\\
\midrule
\rowcolor{groupbg}\multicolumn{6}{@{}l}{\emph{Qwen3.5-4B: shared adapters and tree search (Tables~\ref{tab:test16} and \ref{tab:test16_domains})}}\\
Uniform GRPO, shared & Val & 39.3 & 30.7 & 37.9 & \pmsd{36.0}{4.6}\\
Uniform GRPO, shared & Test & 36.8 & 24.7 & 27.4 & \pmsd{29.6}{6.4}\\
Action-balanced GRPO, shared & Val & 37.1 & 39.3 & 30.7 & \pmsd{35.7}{4.5}\\
Action-balanced GRPO, shared & Test & 33.7 & 20.0 & 29.5 & \pmsd{27.7}{7.0}\\
Action-balanced + GIF-MCTS & Test & 44.7 & 29.5 & 36.3 & \pmsd{36.8}{7.6}\\
Effect-stratified GRPO, shared & Val & 23.6 & 44.3 & 35.0 & \pmsd{34.3}{10.4}\\
Effect-stratified GRPO, shared & Test & 47.4 & 25.3 & 40.5 & \pmsd{37.7}{11.3}\\
Effect-stratified + GIF-MCTS, shared & Test & 33.2 & 32.1 & 28.9 & \pmsd{31.4}{2.2}\\
\rowcolor{oursbg}\textbf{\method{} (decoupled)} & Test & 47.9 & 35.8 & 48.9 & \textbf{\pmsd{44.2}{7.3}}\\
\method{} + GIF-MCTS & Test & 36.8 & 37.4 & 34.7 & \pmsd{36.3}{1.4}\\
\midrule
\rowcolor{groupbg}\multicolumn{6}{@{}l}{\emph{Qwen3.5-4B: decoupled reward ablation, outcome RL, and distillation (Tables~\ref{tab:ablation} and \ref{tab:ablation_full}, Figure~\ref{fig:asymmetry}a)}}\\
Uniform GRPO, decoupled & Val & 49.3 & 30.7 & 35.0 & \pmsd{38.3}{9.7}\\
Uniform GRPO, decoupled & Test & 28.9 & 26.3 & 34.7 & \pmsd{30.0}{4.3}\\
Action-balanced GRPO, decoupled & Val & 30.7 & 52.1 & 38.6 & \pmsd{40.5}{10.8}\\
Action-balanced GRPO, decoupled & Test & 39.5 & 29.5 & 44.2 & \pmsd{37.7}{7.5}\\
\rowcolor{oursbg}\textbf{\method{} (decoupled)} & Val & 50.7 & 55.0 & 51.4 & \textbf{\pmsd{52.4}{2.3}}\\
Outcome RL (separate outcome adapter) & Val & 45.0 & 47.1 & 40.0 & \pmsd{44.0}{3.6}\\
Frontier-distilled SFT + state effect GRPO & Val & 51.4 & 55.7 & 45.0 & \pmsd{50.7}{5.4}\\
Frontier-distilled SFT + state effect GRPO & Extra-Test & 75.6 & 78.9 & 87.8 & \pmsd{80.7}{6.3}\\
\midrule
\rowcolor{groupbg}\multicolumn{6}{@{}l}{\emph{Qwen3.5-9B: scaling, pooling, outcome RL, and reasoning-mode RL (Table~\ref{tab:extensions_full} and Figure~\ref{fig:extensions})}}\\
Non-thinking \method{} & Val & 44.3 & 47.1 & 43.6 & \pmsd{45.0}{1.9}\\
Non-thinking \method{} & Extra-Test & 60.0 & 70.0 & 81.1 & \pmsd{70.4}{10.6}\\
\quad + reasoning pool ($2\times$ calls) & Val & 56.4 & 59.3 & 57.1 & \pmsd{57.6}{1.5}\\
\quad + reasoning pool ($2\times$ calls) & Extra-Test & 76.7 & 85.6 & 85.6 & \pmsd{82.6}{5.1}\\
Outcome RL from re-trained SFT & Val & 45.7 & 41.4 & 40.7 & \pmsd{42.6}{2.7}\\
Trace-SFT + non-thinking effect GRPO & Val & 28.6 & 9.3 & 49.3 & \pmsd{29.0}{20.0}\\
Trace-SFT + non-thinking effect GRPO & Extra-Test & 51.1 & 2.2 & 80.0 & \pmsd{44.4}{39.3}\\
\rowcolor{oursbg}Reasoning \method{} & Val & 40.0 & 68.6 & 60.7 & \pmsd{56.4}{14.8}\\
\rowcolor{oursbg}\textbf{Reasoning \method{} (2 runs)} & Test & 64.2 & 63.7 & -- & \textbf{\pmsd{64.0}{0.4}}\\
\rowcolor{oursbg}\textbf{Reasoning \method{}} & Extra-Test & 85.6 & 95.6 & 84.4 & \textbf{\pmsd{88.5}{6.1}}\\
\bottomrule
\end{tabularx}
\end{table*}

\section{Reward and Phase Analyses}
\label{app:analysis}

This appendix extends RQ2 to RQ4 with the reward landscape, the full reward and adapter ablations, and
the analysis of outcome RL and goal-reaching logs.

\begin{table}[t]\centering\scriptsize
\setlength{\tabcolsep}{3.0pt}
\caption{Shared and decoupled adapter and selection variants, extending Table~\ref{tab:decoupled}
(\%, three-run means; default planner except the last block). \emph{Effect sel.}: state candidates
ranked by effect-stratified and plain accuracy (default unless noted). \emph{Strat.\ outcome}:
outcome prompts scored with effect-stratified outcome accuracy on the 24 RL or all 34 deterministic
MiniGrid training levels, with transition-averaged selection. \emph{Outcome RL proc.\ only}: procedural outcome prompts only.
\emph{No outcome RL}: state-only GRPO. \emph{BabyAI}: the five BabyAI interaction tasks of Test;
\emph{Mixed}: the other 14 Test tasks; \emph{All}: all 19 Test tasks; \emph{Total}: Validation and
Test. Bold: best.}
\label{tab:decoupled_full}
\begin{tabularx}{\columnwidth}{@{}Xccccc@{}}
\toprule
& & \multicolumn{3}{c}{Test} & \\
\cmidrule(lr){3-5}
Method & Val & Mixed & BabyAI & All & Total\\
\midrule
SFT (effect sel.) & 25.7 & 43.6 & \textbf{42.0} & 43.2 & 35.8\\
\quad + prec.\ \& opt. & 24.3 & 40.0 & \textbf{42.0} & 40.5 & 33.6\\
\midrule
\rowcolor{groupbg}\multicolumn{6}{@{}l}{\emph{One shared adapter for both phases}}\\
Effect GRPO & 37.1 & 45.2 & 30.7 & 41.4 & 39.6\\
\quad + length tie-break & 39.0 & 44.8 & 30.7 & 41.1 & 40.2\\
\quad + prec.\ \& opt. & 38.3 & 46.2 & 22.0 & 39.8 & 39.2\\
\quad strat.\ outcome, 24 MiniGrid & 35.7 & 40.2 & 27.3 & 36.8 & 36.4\\
\quad strat.\ outcome, 34 MiniGrid & 30.7 & 47.1 & 15.3 & 38.8 & 35.4\\
\quad outcome RL proc.\ only & 32.6 & 34.3 & 15.3 & 29.3 & 30.7\\
\quad no outcome RL & 25.0 & 38.6 & 20.7 & 33.9 & 30.1\\
\midrule
\rowcolor{groupbg}\multicolumn{6}{@{}l}{\emph{Phase-decoupled adapters}}\\
Uniform GRPO adapter & 38.1 & 35.5 & 19.3 & 31.2 & 34.1\\
Effect GRPO (effect sel.) & 51.0 & 36.2 & 24.0 & 33.0 & 40.6\\
\quad + length tie-break & 49.3 & 40.0 & 26.0 & 36.3 & 41.8\\
\quad + optimism filtering & 49.3 & 50.0 & 24.7 & 43.3 & 45.9\\
\quad + prec.\ \& opt.\ (\method{}) & 50.5 & 50.0 & 28.7 & \textbf{44.4} & 47.0\\
\midrule
\rowcolor{groupbg}\multicolumn{6}{@{}l}{\emph{Revised planner (Section~\ref{sec:planner})}}\\
SFT (prec.\ \& opt.) & 25.7 & 39.3 & 28.0 & 36.3 & 31.8\\
Effect GRPO, dec.\ (effect) & 50.0 & 37.4 & 22.7 & 33.5 & 40.5\\
\quad + optimism filtering & 51.0 & \textbf{51.2} & 22.0 & 43.5 & 46.7\\
\rowcolor{oursbg}\textbf{\method{}} (prec.\ \& opt.) & \textbf{52.4} & 50.7 & 26.0 & 44.2 & \textbf{47.7}\\
\bottomrule
\end{tabularx}
\end{table}

\subsection{Reward Landscape and Collapse}

For the reward-landscape check, we score three reference programs, \code{exact}, \code{noop}, and
\code{pickup\_only}, directly on 63 MiniGrid training buffers spanning 21 environments with three
disjoint slices each, as well as all seven Validation grid buffers, without calling an LLM. For the
advantage study, we score sampled state programs from two SFT checkpoints. The intermediate checkpoint
yields 104 Validation drafts containing 37 shortcuts and 20 interactive programs, while the final SFT
checkpoint yields 102 Validation drafts with 19 shortcuts and 32 interactive programs alongside 158 Test
drafts with 17 shortcuts and 44 interactive programs. A draft is labeled a no-op shortcut if its
navigation accuracy is at least 90\% with 0\% accuracy on effective interactions, and interactive if
effective-interaction accuracy is positive. GRPO advantages are $z$-scored within each environment's
candidate group. Over 121 mixed pairs from the intermediate checkpoint, both effect-stratified rewards
cut pairwise inversions in half, from 26.5\% to 13.2\%, compared with 23.1\% for action-balanced GRPO
without field credit, and flip mean shortcut advantage from $+0.11$ under the uniform reward to $-0.03$
with field credit and $-0.06$ without it. Tables~\ref{tab:ablation_full} and \ref{tab:ablation_envs}
give the full and per-environment reward ablations, and Figure~\ref{fig:diff} contrasts the generated
code on \code{DoorKey-6x6}.

\begin{table*}[p]\centering\footnotesize
\setlength{\tabcolsep}{3.8pt}
\caption{Full reward ablation from identical SFT weights, extending Table~\ref{tab:ablation}.
\emph{Trans.}: single-step transition accuracy (0--1) when the GRPO adapter writes both programs, as in
the shared rows of Table~\ref{tab:test16}; DeepSeek-V3 671B reaches 0.983 on Validation.
\emph{Pickup} and \emph{Toggle}: effective grid interaction accuracy of the state program (\%).
\emph{Control}: closed-loop success (\%) with the SFT outcome adapter under the revised planner.
\emph{Shortcut}: late-training MiniGrid shortcut rate (\%), with ``--'' where not logged. Per
environment: Table~\ref{tab:ablation_envs}. Bold: best.}
\label{tab:ablation_full}
\begin{tabularx}{\textwidth}{@{}X cccc c cccc c c@{}}
\toprule
& \multicolumn{4}{c}{Validation} & & \multicolumn{4}{c}{Test} & & Train\\
\cmidrule(lr){2-5}\cmidrule(lr){7-10}\cmidrule(lr){12-12}
Reward / Model & Trans. & Pickup & Toggle & Control & & Trans. & Pickup & Toggle & Control & & Shortcut$\downarrow$\\
\midrule
SFT (initialization) & 0.790 & 30.9 & 76.4 & 25.7 & & 0.799 & 23.6 & 59.1 & 36.3 & & --\\
\midrule
\rowcolor{groupbg}\multicolumn{12}{@{}l}{\emph{SFT + GRPO (mean of three training runs)}}\\
Uniform (standard RL) & 0.813 & 9.7 & 56.4 & 38.3 & & 0.752 & 1.9 & 34.5 & 30.0 & & 51.7\\
Action-balanced & 0.850 & 38.1 & 57.0 & 40.5 & & 0.783 & 30.4 & 54.0 & 37.7 & & --\\
\midrule
\rowcolor{groupbg}\multicolumn{12}{@{}l}{\emph{Single-run reward ablations}}\\
Action-balanced, no field credit & 0.769 & 28.2 & 20.2 & -- & & 0.719 & 34.8 & 28.1 & -- & & \textbf{6.2}\\
Effect-stratified + field credit & 0.769 & 3.2 & 7.4 & -- & & 0.679 & 0.0 & 11.9 & -- & & 57.3\\
\midrule
\rowcolor{oursbg}\textbf{Effect-stratified (\method{})} & \textbf{0.878} & \textbf{84.2} & \textbf{79.9} & \textbf{52.4} & & \textbf{0.800} & \textbf{81.6} & \textbf{79.4} & \textbf{44.2} & & 14.1\\
\bottomrule
\end{tabularx}
\end{table*}

\begin{table*}[p]\centering\scriptsize
\setlength{\tabcolsep}{2.4pt}
\caption{Per-environment reward-ablation closed-loop success (\%) on Validation (left) and Test
(right). Uni., Act., and Eff.\ report three-run means for the uniform,
action-balanced, and effect-stratified rewards; Act.$-$FC and Eff.$+$FC are single-run ablations
for action-balanced without field credit and effect-stratified with field credit. All arms use one
shared adapter, the default planner, and selection of one joint program by transition-averaged
accuracy, so means differ from Tables~\ref{tab:decoupled_full} and \ref{tab:test16}. Bold: highest arm mean.}
\label{tab:ablation_envs}
\begin{tabularx}{\textwidth}{@{}Xcccccc@{\hspace{10pt}}Xcccccc@{}}
\toprule
\multicolumn{7}{@{}c}{Validation} & \multicolumn{7}{c@{}}{Test}\\
\cmidrule(r){1-7}\cmidrule(l){8-14}
Environment & SFT & Uni. & Act. & Eff. & Act.$-$FC & Eff.$+$FC &
Environment & SFT & Uni. & Act. & Eff. & Act.$-$FC & Eff.$+$FC\\
\midrule
UnlockPickup & 0 & 0.0 & 0.0 & 0.0 & 0 & 0 & DoorKey-6x6 & 100 & 0.0 & 33.3 & 66.7 & 0 & 0\\
Fetch-6x6-N2 & 0 & 26.7 & 70.0 & 53.3 & 50 & 0 & Empty-Random-6x6 & 100 & 100.0 & 66.7 & 100.0 & 100 & 100\\
RedBlueDoors-6x6 & 0 & 60.0 & 36.7 & 56.7 & 50 & 0 & LavaGapS5 & 100 & 50.0 & 100.0 & 83.3 & 100 & 100\\
PutNear-6x6-N2 & 0 & 13.3 & 20.0 & 10.0 & 0 & 0 & GoToObject-8x8-N2 & 80 & 3.3 & 6.7 & 0.0 & 0 & 0\\
OpenDoorsOrderN2 & 90 & 80.0 & 80.0 & 73.3 & 50 & 0 & MultiRoom-N2-S4 & 100 & 33.3 & 33.3 & 33.3 & 100 & 100\\
GoToLocal & 10 & 60.0 & 76.7 & 83.3 & 60 & 40 & ObstructedMaze-1Dlh & 0 & 0.0 & 0.0 & 0.0 & 0 & 0\\
PickupLoc & 90 & 3.3 & 43.3 & 66.7 & 0 & 20 & ActionObjDoor & 30 & 63.3 & 56.7 & 53.3 & 70 & 30\\
Pong & 30 & 33.3 & 40.0 & 16.7 & 0 & 30 & FindObjS5 & 0 & 16.7 & 20.0 & 46.7 & 30 & 20\\
Breakout & 10 & 10.0 & 40.0 & 70.0 & 10 & 0 & GoToObjDoor & 40 & 56.7 & 53.3 & 73.3 & 50 & 60\\
Crafting & 100 & 100.0 & 66.7 & 100.0 & 100 & 100 & Catch & 60 & 56.7 & 63.3 & 66.7 & 60 & 40\\
CliffWalking & 0 & 0.0 & 0.0 & 0.0 & 0 & 0 & Freeway & 0 & 36.7 & 16.7 & 33.3 & 70 & 100\\
Taxi & 0 & 0.0 & 0.0 & 0.0 & 0 & 0 & Snake & 0 & 16.7 & 50.0 & 46.7 & 0 & 0\\
CartPole & 0 & 76.7 & 63.3 & 50.0 & 0 & 0 & Flappy & 0 & 0.0 & 0.0 & 0.0 & 0 & 0\\
MountainCar & 0 & 0.0 & 0.0 & 0.0 & 0 & 0 & Acrobot & 0 & 0.0 & 0.0 & 0.0 & 0 & 0\\
\cmidrule(l){8-14}
& & & & & & & Pickup & 40 & 23.3 & 13.3 & 13.3 & 20 & 20\\
& & & & & & & PutNextLocalS5N3 & 70 & 3.3 & 6.7 & 26.7 & 0 & 0\\
& & & & & & & OpenDoor & 100 & 86.7 & 86.7 & 76.7 & 90 & 80\\
& & & & & & & Unlock & 0 & 6.7 & 10.0 & 6.7 & 0 & 0\\
& & & & & & & UnblockPickup & 0 & 6.7 & 10.0 & 10.0 & 0 & 0\\
\midrule
\rowcolor{oursbg}\textbf{Mean} & 23.6 & 33.1 & 38.3 & \textbf{41.4} & 22.9 & 13.6 & \textbf{Mean} & \textbf{43.2} & 29.5 & 33.0 & 38.8 & 36.3 & 34.2\\
\bottomrule
\end{tabularx}
\end{table*}

\begin{figure*}[p]\centering\scriptsize
\setlength{\tabcolsep}{6pt}
\begin{tabularx}{\textwidth}{@{}X@{\hspace{10pt}}X@{}}
\toprule
\cellcolor{groupbg}\textbf{GRPO uniform}: 90.3\% transition acc., 0\% control &
\cellcolor{oursbg}\textbf{\method{}}: 100.0\% transition acc., 100\% control\\
\midrule
\begin{minipage}[t]{\linewidth}\ttfamily\raggedright
new["step"] = state["step"] + 1\\
if action == 0: new["dir"] = (dir - 1) \% 4\\
elif action == 1: new["dir"] = (dir + 1) \% 4\\
elif action == 2:\\
\quad dx, dy = dirs[dir]\\
\quad if grid[y+dy][x+dx] == ".":\\
\quad\quad new["x"], new["y"] = x+dx, y+dy\\
\emph{\# Actions 3 (pickup), 4 (drop), 5 (toggle)}\\
\emph{\# omitted completely $\rightarrow$ no-op shortcut}\\
return new
\end{minipage}
&
\begin{minipage}[t]{\linewidth}\ttfamily\raggedright
\emph{\# Actions 0--2 move/turn (entering "." or "d")}\\
elif action == 3: \emph{\# pickup key}\\
\quad if carrying == "none" and grid[fy][fx] == "K":\\
\quad\quad carrying = "key\_" + o["c"]; objects.pop(i)\\
\quad\quad grid[fy][fx] = "."\\
elif action == 4: \emph{\# drop key \& sort objects}\\
\quad if carrying != "none" and grid[fy][fx] == ".":\\
\quad\quad grid[fy][fx] = "K"; objects.append(...)\\
\quad\quad carrying = "none"\\
elif action == 5: \emph{\# toggle / unlock door}\\
\quad if st == "locked" and carrying.startswith("key\_"):\\
\quad\quad o["state"] = "open"; grid[fy][fx] = "d"
\end{minipage}\\
\bottomrule
\end{tabularx}
\caption{Excerpts from the $\Tfit$-selected state programs for the unseen
\code{MiniGrid-DoorKey-6x6} environment. The program trained with uniform GRPO omits all
interaction branches; it attains 90.3\% transition accuracy, but the door can never be
opened during planning (0\% closed-loop success). The program trained with the effect-stratified
reward implements pickup, drop, and unlocking correctly (100.0\% accuracy and 100\% success).}
\label{fig:diff}
\end{figure*}

\subsection{Phase Asymmetry and Selection}

\begin{figure*}[t]\centering
\includegraphics[width=\textwidth]{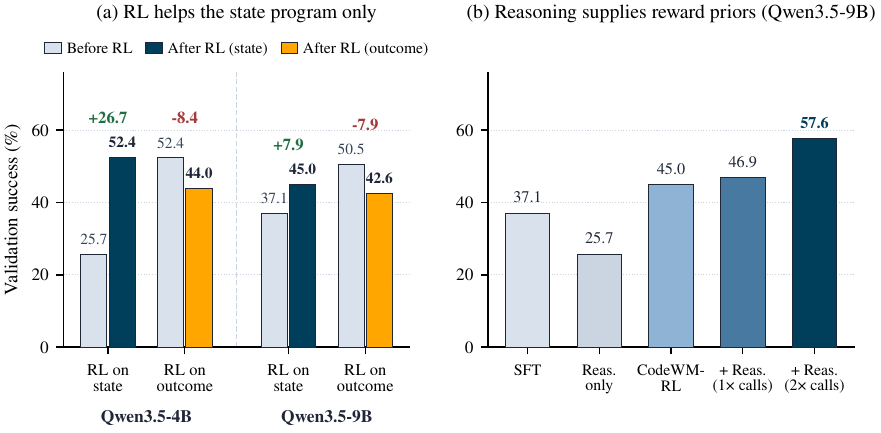}
\caption{Replay RL improves the state program, not the outcome program. (a)~Validation success before
and after RL on one phase while holding the other phase and selector fixed (deltas above bars). State
RL: \method{} vs.\ SFT. Outcome RL: effect-stratified outcome GRPO vs.\ its SFT initialization. Three-run
means, revised planner. (b)~Qwen3.5-9B outcome-program priors: SFT, native reasoning alone, \method{}, and
\method{} pooled with reasoning samples at $1\times$ and $2\times$ call budgets.}
\label{fig:asymmetry}
\end{figure*}

To isolate outcome RL, we keep the state adapter of each \method{} run, train a separate outcome
adapter with GRPO from the SFT checkpoint, and apply the selector of Section~\ref{sec:decoupled}.
Figure~\ref{fig:asymmetry}a summarizes the results and Table~\ref{tab:per_seed} lists each run.
Effect-stratified outcome RL drops Qwen3.5-4B Validation success from 52.4\% to 44.0\% across the
three runs. On Qwen3.5-9B, it lowers Validation success from 50.5\% for a re-trained SFT baseline,
whose three runs score 52.9\%, 51.4\%, and 47.1\%, to 42.6\%. In a single Qwen3.5-4B run, a
precision-gated outcome reward that also scores held-out reward transitions reaches 33.6\%. In the
generated programs, outcome RL replaces mission-specific rules with a generic goal-tile and timeout
rule that fits reward-free logs but misleads BFS.

We also checked whether supplying goal rewards in $\Tfit$ fixes outcome synthesis by replacing the last
four of the eight Validation fit episodes with simulator-planned trajectories on the same seeds, keeping
buffer size constant. Passing these logs to the outcome phase and selector drops \method{} Validation
success from 52.4\% to 43.3\%, with the three runs scoring 32.9\%, 50.0\%, and 47.1\%, because
goal-reaching episodes crowd out the failure transitions that expose termination rules.
Table~\ref{tab:decoupled_full} lists all shared and decoupled adapter and selection variants.

\section{Scaling, Priors, and Transfer}
\label{app:extensions}

This appendix details the RQ5 experiments, additional RL ablations, and zero-shot transfer to
external benchmarks.

\subsection{9B Scaling, Reasoning, and Distillation}

Table~\ref{tab:extensions_full} compiles all scaling, cross-family, reasoning-mode RL, and distillation
runs on Validation and Extra-Test under the revised planner.

\begin{table}[t]\centering\footnotesize
\setlength{\tabcolsep}{4pt}
\caption{Closed-loop success (\%) on Validation and Extra-Test under the revised planner with selectors
frozen on Validation, extending Figure~\ref{fig:extensions}. All Qwen3.5 \method{}, reasoning-pool,
non-thinking GRPO, and frontier-distilled GRPO rows are three-run means; the Llama-3.1-8B and trace-SFT
rows are single runs. All rows use 16 calls per phase unless noted. Per-run results:
Table~\ref{tab:per_seed}. Bold: best trained.}
\label{tab:extensions_full}
\begin{tabularx}{\columnwidth}{@{}Xcc@{}}
\toprule
Method & Val & Extra-Test\\
\midrule
\rowcolor{groupbg}\multicolumn{3}{@{}l}{\emph{References}}\\
Real simulator (bound) & 91.4 & --\\
Claude Opus 5.5, zero-shot & 88.6 & 97.8\\
Gemini 3.1 Pro, zero-shot & 87.9 & 97.8\\
gpt-oss-120b, zero-shot & 75.0 & 85.6\\
\midrule
\rowcolor{groupbg}\multicolumn{3}{@{}l}{\emph{Non-thinking students}}\\
Qwen3.5-4B SFT & 25.7 & 47.8\\
\rowcolor{oursbg}Qwen3.5-4B \method{} & 52.4 & 55.9\\
Qwen3.5-9B SFT & 37.1 & 58.9\\
\rowcolor{oursbg}Qwen3.5-9B \method{} & 45.0 & 70.4\\
Llama-3.1-8B SFT & 26.4 & 37.8\\
\rowcolor{oursbg}Llama-3.1-8B \method{} & 29.3 & 41.1\\
\midrule
\rowcolor{groupbg}\multicolumn{3}{@{}l}{\emph{Reasoning-mode and distilled students}}\\
Qwen3.5-9B reasoning, untrained & 25.7 & 45.6\\
Qwen3.5-9B trace-SFT, reasoning & 57.1 & 75.6\\
\quad + non-thinking effect GRPO & 29.0 & 44.4\\
\rowcolor{oursbg}Qwen3.5-9B \method{}, reasoning & 56.4 & 88.5\\
\quad + reasoning pool (2$\times$ calls) & \textbf{57.6} & 82.6\\
Qwen3.5-4B SFT, frontier distilled & 51.4 & \textbf{90.0}\\
\quad + effect GRPO, state & 50.7 & 80.7\\
\bottomrule
\end{tabularx}
\end{table}

\paragraph{Qwen3.5-9B outcome priors and pooling.}
The Validation gap between Qwen3.5-9B and Qwen3.5-4B \method{} comes mainly from \code{CartPole}, which drops from
100\% to 0\%, and \code{Pong}, which drops from 100\% to roughly 30\%. The Qwen3.5-9B state model is accurate on
both games, with multiple samples recovering exact \code{CartPole} dynamics. The bottleneck is instead a
rigid Qwen3.5-9B SFT outcome prior: every \code{CartPole} sample terminates when the cart moves 0.4 from center,
fitting $\Tfit$ slightly closer than the 4B rule while killing all long-horizon plans, and every
\code{Pong} sample terminates when the paddle aligns with the ball rather than when the ball misses at
the bottom row. Raising temperature from 0.6 to 1.0 and doubling $k$ produces the exact same rules
across all 16 \code{CartPole} samples and every \code{Pong} sample.

To widen these outcome priors, we combine four native-reasoning samples of up to 1{,}536 thinking tokens
from base Qwen3.5-9B with the four samples of Qwen3.5-9B \method{}, yielding 32 calls per phase and selecting
state and outcome programs separately across the combined pool. Averaged over the three runs in Table~\ref{tab:per_seed}, this pooling lifts Validation success to
57.6\%, compared with 46.4\% when pooled with Qwen3.5-9B SFT, and raises Extra-Test success to 82.6\%,
compared with 70.4\% for \method{} alone and 45.6\% for base Qwen3.5-9B reasoning. At equal budget with
two samples from each source, pooling yields 46.9\% on Validation and 70.7\% on Extra-Test. As shown in Figure~\ref{fig:asymmetry}b, the gains come chiefly from
\code{CartPole} at 90--100\% and \code{RedBlueDoors} at 100\% across all three runs, where the selector
picks the \method{} state program in 2/3 runs and the reasoning outcome program in all 3/3.

\paragraph{Reasoning-trace SFT and reasoning GRPO.}
To fit both capabilities into one 16-call model, we draw four reasoning completions per task from
Qwen3.5-9B on training worlds disjoint from all evaluation splits and keep one completion that is exact
on both $\Tfit$ and held-out transitions. If all four attempts fail on a procedural task, we resample
once with a private hint, which is the reference procedural program or, for 22 MiniGrid traces, a
verified distillation program, and discard any trace that references the hint. From this procedure, we
collect 188 verified traces across 176 worlds, comprising 63 state and 125 outcome traces, of which 168
fit within 6{,}144 tokens and are upsampled $8\times$ into SFT. The resulting Qwen3.5-9B adapter scores
47.9\% on Validation without thinking, 57.1\% with a 1{,}536-token thinking budget, 75.6\% on
Extra-Test, and 5/14 strict passes on Validation.

Running non-thinking effect-stratified GRPO on this trace-SFT adapter breaks its reasoning format,
cutting reasoning-mode success to 29.0\% on Validation and 44.4\% on Extra-Test across three runs. Training
effect-stratified GRPO directly in reasoning mode with a 1{,}536-token thinking budget while keeping the
trace-SFT outcome adapter resolves this regression, with per-run results in
Table~\ref{tab:per_seed}. On Extra-Test, all three runs beat trace-SFT's 75.6\% at 85.6\%, 95.6\%, and
84.4\%, averaging 88.5 $\pm$ 6.1\%. On Validation, Runs 2 and 3 exceed trace-SFT's 57.1\% at 68.6\%
and 60.7\%, whereas Run 1 drops to 40.0\% and pulls the three-run mean to 56.4 $\pm$ 14.8\%. On the
19 Test tasks, both evaluated runs surpass trace-SFT at 57.9\% and zero-shot DeepSeek-V3 671B at
61.6\%, reaching 64.2\% and 63.7\% for a mean of 64.0 $\pm$ 0.4\%; the two runs score 69.3\%
and 67.1\% on the 14 mixed-domain tasks and 50.0\% and 54.0\% on the five BabyAI interaction tasks. In Run 1, updating on outcome prompts and normalizing zero-match
continuous-control groups shortened \code{CartPole} traces. Restricting reasoning GRPO to state-only
prompts with a 0.15 minimum reward-spread gate and rare-effect gating restores \code{CartPole} from 0\%
to 100\% and raises that run to 58.6\% on Validation.

\paragraph{Llama-3.1-8B replication and frontier distillation.}
Under the revised planner, fine-tuning Llama-3.1-8B-Instruct \citep{llama3} on the Qwen3.5-4B SFT
mixture reaches 26.4\% on Validation, 38.4\% on Test, and 37.8\% on Extra-Test. On this weaker backbone,
mixing real MiniGrid prompts into GRPO puts almost three-fifths of real-environment updates on
navigation-only levels with no pickup actions, erasing SFT key-door templates. Running state-only
effect-stratified GRPO only on the ten procedural families, with a 0.15 reward-spread gate, learning
rate $3\times10^{-6}$, and 40 updates, keeps interaction templates intact and lifts success over SFT to
29.3\% on Validation and 41.1\% on Extra-Test. On Validation, this raises \code{Breakout}
from 60\% to 100\% and \code{Fetch} from 0\% to 40\% with zero MiniGrid regressions.

For frontier distillation, we run Claude Opus 5.5 and gpt-oss-120b under the same probe protocol on 63
training environments disjoint from all evaluation splits, RL pools, and evaluation BabyAI family stems,
keeping only strict-passing turns. Claude Opus 5.5 contributes 193 of 252 samples across 50
environments, and gpt-oss-120b contributes 50 of 247 samples across 18 environments. Splitting passing
phases and dropping trivial MiniGrid levels leaves 809 examples, which are repeated $2\times$ in SFT and
lift Qwen3.5-4B SFT from 25.7\% to 51.4\% on Validation and from 47.8\% to 90.0\% on Extra-Test under the
revised planner.

\subsection{Additional RL Ablations}

We first vary the RL task pool, reporting three-run means under the default planner. Adding six extra
games, \code{bounce}, \code{duffing}, \code{invaders}, \code{maze}, \code{reacher}, and
\code{vanderpol}, weighted equally with MiniGrid levels drops Validation success to 34.8\%. On the four
continuous games, candidates in a group cluster at nearly identical low rewards, so GRPO normalization
turns differences smaller than 0.01 into 15--25 noisy gradient steps that displace MiniGrid updates.
Limiting the pool to 35 non-trivial MiniGrid levels plus the two discrete games \code{maze} and
\code{invaders} under uniform sampling, while zeroing advantages whenever group reward range falls below
0.05, restores 46--65 MiniGrid updates per run. Validation success recovers to 45.0\%, and MiniGrid success
rises from 42.9\% to 54.3\%, close to the 56.7\% of \method{}.

We also tested three modifications to $\Tfit$-only effect-stratified state RL:
\begin{itemize}[leftmargin=1.2em]
  \item \emph{Plannability bonus:} Under the default planner, adding a closed-loop plannability term yields
        30.7\% on Validation across three runs, against 33.8\% without it.
  \item \emph{Held-out reward evaluation:} In a single run, scoring the state reward on held-out
        transitions gives 34.3\% on Validation and 47.8\% on Extra-Test while collapsing
        \code{MountainCar} fit from 0.98 to 0.09; after frontier distillation it reaches 50.0\% on
        Validation and 82.2\% on Extra-Test, versus 50.7\% and 80.7\% for $\Tfit$-based GRPO.
  \item \emph{Active exploration:} Replacing two random $\Tfit$ episodes mid-repair with model-planned
        rollouts using 10\% random actions lowers Validation success from 52.4\% to 39.1\%, with the
        three runs scoring 37.9\%, 47.9\%, and 31.4\%.
\end{itemize}

\subsection{External Zero-Shot Transfer}
\label{app:ext6}

\begin{table}[t]\centering\scriptsize
\setlength{\tabcolsep}{2.4pt}
\caption{External zero-shot transfer of Qwen3.5-4B models: closed-loop success (\%) over 10 unseen
environment seeds with the revised planner. \method{} reports its three training runs R1--R3 and their
mean. Bold: best per row, with \method{} compared by its mean.}
\label{tab:ext6}
\begin{tabularx}{\columnwidth}{@{}X ccc cccc@{}}
\toprule
& & & & \multicolumn{4}{c}{\method{}}\\
\cmidrule(lr){5-8}
Environment & Rand. & Base & SFT & R1 & R2 & R3 & Mean\\
\midrule
\rowcolor{groupbg}\multicolumn{8}{@{}l}{\emph{AutumnBench}}\\
\code{7WWW9} & 30 & \textbf{80} & \textbf{80} & 50 & 50 & 80 & 60.0\\
\code{QFSVC} & 0 & \textbf{100} & \textbf{100} & 90 & 100 & 0 & 63.3\\
\rowcolor{groupbg}\multicolumn{8}{@{}l}{\emph{MinAtar}}\\
\code{breakout} & \textbf{10} & \textbf{10} & 0 & 0 & 0 & 0 & 0.0\\
\code{space\_invaders} & 0 & 0 & 0 & 0 & 10 & 10 & \textbf{6.7}\\
\rowcolor{groupbg}\multicolumn{8}{@{}l}{\emph{PDDLGym}}\\
\code{hanoi} & \textbf{20} & 10 & 0 & 10 & 10 & 10 & 10.0\\
\code{blocks} & 0 & 0 & 0 & 0 & 0 & 0 & 0.0\\
\midrule
\rowcolor{oursbg}\textbf{Mean} & 10.0 & \textbf{33.3} & 30.0 & 25.0 & 28.3 & 16.7 & 23.3\\
\bottomrule
\end{tabularx}
\end{table}

We evaluate frozen Qwen3.5-4B base, SFT, and \method{} checkpoints zero-shot on two tasks each from three
external suites that do not overlap with our training generators: \code{7WWW9} and \code{QFSVC} from
AutumnBench \citep{autumnbench} via the Autumn interpreter, deterministic \code{breakout} and
\code{space\_invaders} from MinAtar \citep{minatar}, and \code{hanoi} and \code{blocks} from PDDLGym
\citep{pddlgym}. Each task provides a symbolic state, starts from a seeded random warm-up, and runs
under the same call budget, selector, and revised planner over 10 unseen seeds. Success requires
reaching the goal on AutumnBench and PDDLGym, or reaching return $\ge 3$ on \code{breakout} and $\ge 7$
on \code{space\_invaders}. Hand-written exact models achieve 98.3\% under the same planner, so errors
come from model transfer rather than planning. In Table~\ref{tab:ext6}, all Qwen3.5-4B models stay near zero on
MinAtar and PDDLGym, while the base model and SFT beat \method{} on AutumnBench: mean next-state
accuracy is 0.65 for base, 0.48 for SFT, and 0.35--0.40 for \method{}, and mean reward accuracy is 0.79,
0.71, and 0.49--0.69, respectively.

\end{document}